\documentclass[10pt,twocolumn,letterpaper]{article}

\usepackage[pagenumbers]{cvpr} 

\usepackage{cuted} 

\usepackage{currfile} 

\usepackage{caption} 

\usepackage{url}
\usepackage{booktabs}
\usepackage{xcolor}
\usepackage{makecell}
\usepackage{subcaption}
\usepackage{graphicx}
\usepackage{array}      
\usepackage[table]{xcolor}  

\usepackage{threeparttable}
\usepackage{algorithm}
\usepackage{amsmath}
\usepackage{algpseudocode}
\usepackage{multirow}

\definecolor{cvprblue}{rgb}{0.21,0.49,0.74}
\usepackage[pagebackref,breaklinks,colorlinks,allcolors=cvprblue]{hyperref}

\def\confName{CVPR}
\def\confYear{2027}

\title{O2RFlow: Object-to-Robot Flow for Embodiment-Agnostic One-Shot Imitation from Human Video}

\author{Pavan Mantripragada \and Tszyu Mickey Lin \and Sehaj Singh \and Cornelia Ferm\"uller \and Yiannis Aloimonos\\
University of Maryland, College Park \\
 \url{https://O2RFlow.github.io}
}

\begin{document}
\maketitle
\begin{strip}
\vspace{-16mm}
\centering
\includegraphics[width=\linewidth]{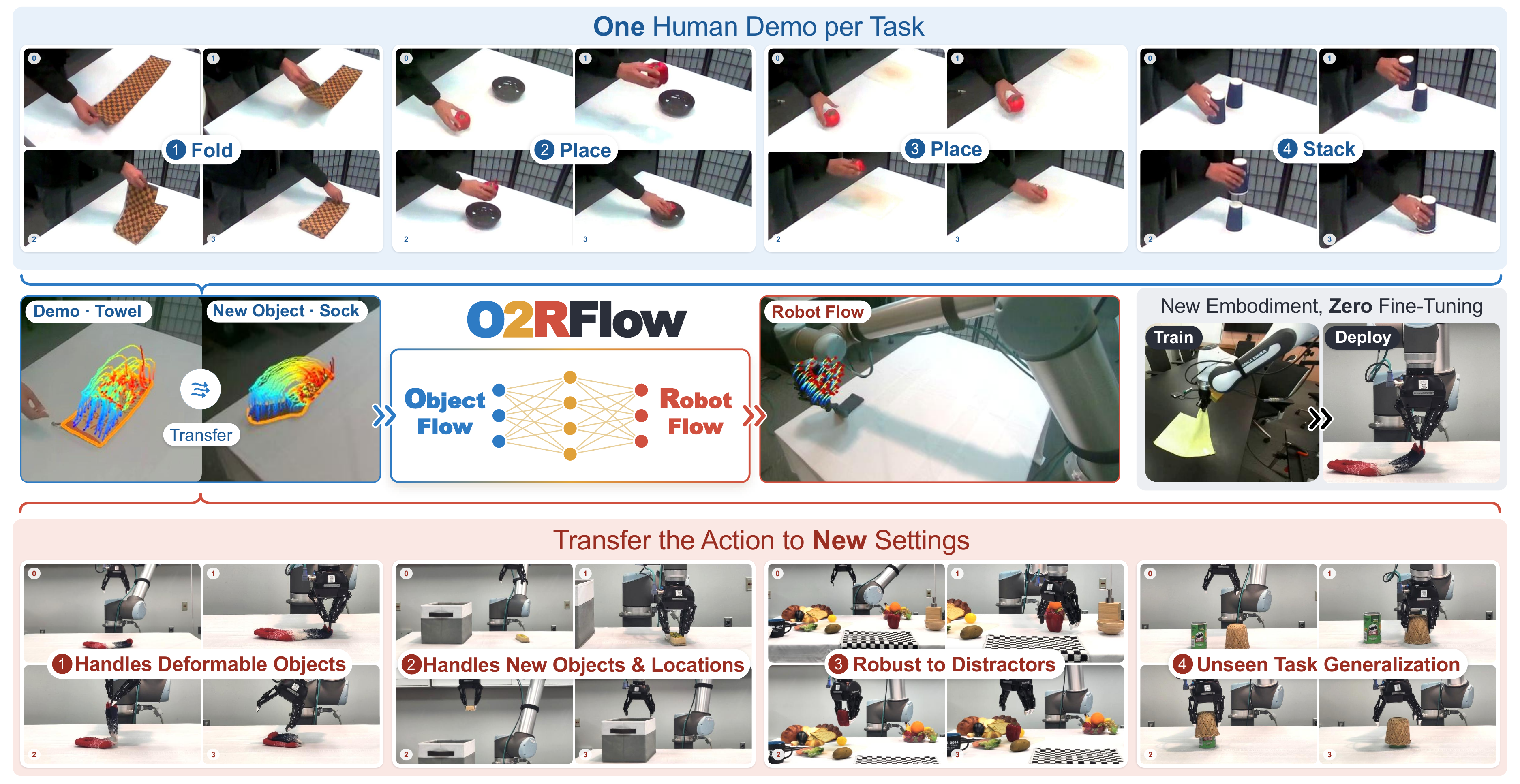}
\captionsetup{hypcap=false}
\captionof{figure}{\textbf{O2RFlow} performs one-shot imitation from a single human RGB-D demonstration per task. Top: the human demonstrations. Middle: object flow extracted from the demonstration is transferred to the new scene, mapped to robot flow by O2RFlow. Trained only on DROID (Franka, Robotiq 2F), the model runs on a UR10 with a Robotiq 3F gripper without fine-tuning. Bottom: robot executions of the corresponding demonstrations in new scenes, with deformable objects, new object instances and placements, distractors, and a task unseen in training.}
\captionsetup{hypcap=true}
\label{fig:\currfilebase}%
\end{strip}
\begin{abstract}
One-shot imitation aims to teach a robot a task from a single human video. Existing methods either learn a robot-specific mapping to imitate the demonstration or assume the object moves rigidly with the hand. We address both issues in two steps. A flow transfer pipeline extracts the object motion from a human demonstration and transfers it to a new scene with different objects, locations, and distractors. Unlike prior flow-based methods, our approach explicitly accounts for changes in scene composition and spatial configuration. O2RFlow then predicts how the robot's surface should move to produce that object motion. Trained once on an existing robot dataset, O2RFlow performs one-shot imitation of tasks involving rigid, articulated, and deformable objects on a robot absent from that dataset, and generalizes to an unseen task. We further show that predicting surface flow is more robust to a change of embodiment than predicting actions directly.
\end{abstract}


\section{Introduction}
\label{sec:intro}

Generalist policies trained on large teleoperation corpora still depend on fine-tuning with target-platform data to run on a new embodiment \cite{RT2, Octo, OpenVLA, pi0, pi05, GR00T, GeminiRobotics}. Training on in-domain human demonstrations removes robot data but still needs tens of demonstrations per task \cite{PointPolicy, EgoZero, HumanEgo} or a few videos to adapt a motion prior \cite{TraceGen}. One-shot methods \cite{DITTO, YOTO, ORION, SeeDo} reduce this further to a single human video, extracting a reusable structure from it and re-grounding that structure in the test scene.

Existing one-shot methods recover object or hand trajectories, or a VLM-parsed plan, and transfer them via pose registration, keypoint correspondence, or object graphs \cite{DITTO, YOTO, ORION, SeeDo, HRT1, OKAMI, MimicFunc, SuperMimic}. All assume the object moves rigidly with the hand, excluding articulated and deformable targets. Flow-conditioned policies, by contrast, make no such assumption \cite{ATM, Im2Flow2Act, GeneralFlow, FlowAsFlow}, but their flow-to-action heads are embodiment-specific \cite{ATM, Im2Flow2Act, Track2Act, FlowAsFlow, 3PointTr, AMPLIFY}. Training-free executors \cite{GeneralFlow, 3DFlowAction, NovaFlow} fit a rigid transform to the object flow and compose it with a grasp, reinstating the rigidity assumption. Moreover, flow-based methods obtain their flow from a learned generator conditioned on language, a goal image or a generated video, with demonstrations serving at most as training data. None transfers the flow of a single demonstration to a scene whose objects and layout differ, which is what one-shot imitation requires.

We propose O2RFlow, which predicts robot flow from object flow and recovers executable robot actions via inverse kinematics. Trained only on the DROID dataset \cite{droid}, it transfers to an unseen embodiment. We pair it with our pipeline that extracts object flow from a single human demonstration and transfers it to a new scene, enabling one-shot imitation on a new embodiment without any rigidity assumption on the object. Our contributions are:

\begin{itemize}
    \item O2RFlow, a model that translates object flow into robot flow, so that a single model trained on Franka/Robotiq-2F data executes on a UR10 with a Robotiq 3F gripper without any fine-tuning.
    
    \item One-shot imitation on five tasks (fold, flatten, place, open, stack) from a single RGB-D human demonstration, outperforming one-shot \cite{HRT1, SeeDo} and flow-based \cite{Im2Flow2Act, NovaFlow, GeneralFlow} baselines.

    \item A pipeline that transfers object flow from a single human RGB-D demonstration to a new scene, turning a flow-conditioned executor into a one-shot imitator. It handles non-rigid motion, enabling one-shot imitation of deformable-object tasks that prior methods support only with paired human-robot data.
\end{itemize}
\section{Related Works}

\textbf{Real2Sim2Real.} Instead of transferring trajectories, another line of work reconstructs the demonstration into simulated assets and trains a demonstration-specific policy in sim before real deployment \cite{X-Sim, Real2Gen, Human2Sim2Robot, Video2Sim2Real, Dex-One2Many, HuDOR}. Most target dexterous hands and all require object assets and per-task policy training. O2RFlow needs neither, since a single model trained on robot data maps object flow directly to robot motion.

\textbf{Demo-conditioned policies.} A second line trains policies conditioned on the human video using paired or pseudo-paired human-robot data \cite{Vid2Robot, RHyME, ViVLA, Human2Robot, Gen2Act, HOST}. Whether the pairs are collected, retrieved, or synthesized, the learned video-to-action mapping is specific to the robot the pairs were made for, and generalization is shown over the demonstrating embodiment rather than the executing one. MimicDroid \cite{MimicDroid} avoids pairing by deploying on humanoid hands, which keeps the embodiment gap small, and DemoDiffusion \cite{DemoDiffusion} denoises a retargeted hand trajectory with a pretrained generalist policy, which limits it to embodiments that policy covers. These methods therefore address one-shot imitation on a robot for which data already exists. O2RFlow addresses the complementary setting in which no data from the deployment robot is available.

\textbf{Robot flow as an action representation.} Dense flow on the robot's own geometry has been used as action representation before. ToolFlowNet \cite{ToolFlowNet} predicts tool-point flow from observations within one embodiment and task, PointWorld \cite{PointWorld} uses gripper point flow as the action input to a 3D world model, and \cite{DynPCAction} predicts hand and gripper point-cloud sequences as a pretraining target before learning an action head. These works show that flow on the robot's own points is a more effective action representation than pose or joint space. None predict robot flow from object flow. O2RFlow does, allowing it to act as a better one-shot imitator compared to existing flow-based methods.
\section{Methodology}

We formulate one-shot imitation as transferring the object flow of a human demonstration to a new scene and executing robot actions that reproduce it. Our pipeline has three stages. Sec.~\ref{sec: Flow Transfer from Human demo} extracts object flow from a single human demonstration and transfers it to the current scene. Sec.~\ref{sec: O2RFlow} describes O2RFlow, a learned model that maps object flow to robot flow. Sec.~\ref{sec: Robot-flow to Robot-actions} converts the predicted robot flow into executable robot actions.

\begin{figure*}[t]
    \centering
    \includegraphics[width=\textwidth]{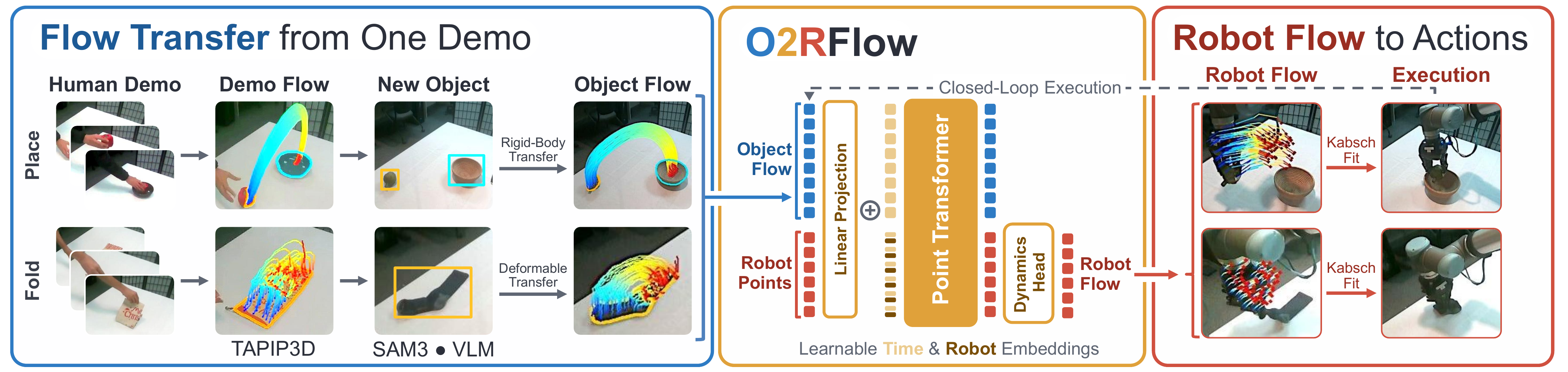}
    \caption{\textbf{Method.} Left (Sec.~\ref{sec: Flow Transfer from Human demo}): TAPIP3D extracts object flow from a single human RGB-D demonstration, a VLM with help of SAM~3 identifies the corresponding object in the new scene, and the flow is transferred either as a rigid-body motion or as a deformable displacement field. Middle (Sec.~\ref{sec: O2RFlow}): features of the transferred object flow and the current robot points are projected, augmented with learnable time and robot embeddings, and passed through a Point Transformer whose dynamics head predicts robot flow. Right (Sec.~\ref{sec: Robot-flow to Robot-actions}): a Kabsch fit converts the predicted robot flow into gripper poses, which are executed in a closed loop by tracking the object points, updating the flow, and re-querying the model.}
    \label{fig: method}
\end{figure*}

\subsection{Flow Transfer from Human Demo}
\label{sec: Flow Transfer from Human demo}

We track the demonstration with TAPIP3D~\cite{tapip3d}, which yields dense 3D point tracks from its RGB-D video, and transfer these tracks to a new scene observed in a single RGB-D frame from the same viewpoint. The objects in the new scene may differ from the demonstrated ones in shape, size, position, and orientation. The result is a 3D trajectory for every visible point of the object to be manipulated. Transfer proceeds in three steps: identifying what moves relative to what in the demonstration, establishing correspondences between the demonstrated and the new objects, and transferring the flow according to the identified goal reference.

\paragraph{Goal reference.}
Tracks on the human, segmented with SAM~3~\cite{sam3} in every frame of the demonstration, are discarded. Objects are detected in the first frame by prompting SAM~3 with the generic query ``object''. The manipulated object is the detection on which the moving tracks start, and we retain all of its tracks $\mathbf{p}_i(t)$. The goal reference is then identified from these tracks. If they end on, or next to, another detection that itself stays still, that detection is the \emph{target}. Otherwise, if the tracks are consistent with a single rigid motion of the whole object, the goal is the location where they end, fixed in the scene. Otherwise, the motion is non-rigid, and the object serves as its own reference.

\paragraph{Object correspondence.}
Objects in the new scene are detected the same way, and a VLM (Claude Opus 5.5) assigns the roles. It sees the demonstration's first frame (manipulated object and target outlined, tracked motion overlaid), its last frame, zoomed crops of both objects, and the new scene with the detections near the demonstrated object and target outlined, numbered and cropped. From these, it selects the object to manipulate and, where applicable, the target. An invalid selection (none, or a target the selected object already rests on) is replaced by the detection closest to the demonstrated one in position, footprint size, and height. The points $\mathbf{q}_j$ of the new object are obtained by back-projecting its mask with the depth.

\paragraph{Point correspondence.}
To relate points across the two objects, each object receives a canonical frame from the minimum-area rectangle enclosing its footprint on the table, given by the rectangle's centre, its two axes and its extents along them. The canonical coordinates $\mathbf{u}$ of a point are its offsets from the centre along the two axes, divided by the corresponding extents. They describe where the point lies within the object's footprint, independently of the object's position, orientation and size, and a point of the new object corresponds to the demonstration location with the same canonical coordinates. A rectangle fixes its axes only up to multiples of $90^\circ$, so the new object's axes are assigned to the demonstrated ones by
\begin{equation}
k^\ast = \arg\min_{k \in \{0,1,2,3\}} \; \frac{|\theta_k|}{\theta_{\max}} + \big| \log r_d - \log r_k \big|
\label{eq:axes}
\end{equation}
where $\theta_k$ is the reorientation implied by assignment $k$, $r_d$ and $r_k$ are the aspect ratios of the demonstrated rectangle and of the new one under assignment $k$, and $\theta_{\max}$ is the largest expected reorientation. This selects the smallest reorientation that keeps long axes on long axes. Because each axis is normalized separately, the correspondence absorbs differences in aspect ratio. It also does not require the two footprints to have the same shape, since each new point only queries the demonstrated motion at its own relative position.

\paragraph{Flow transfer.}
When the object is its own reference, the demonstration is treated as a displacement field over canonical coordinates, and each new point moves with the demonstrated displacement at its corresponding location:
\begin{equation}
\mathbf{q}_j(t) = \mathbf{q}_j + \mathbf{A} \sum_{i \in \mathcal{N}_j} w_{ij} \big( \mathbf{p}_i(t) - \mathbf{p}_i(0) \big)
\label{eq:field}
\end{equation}
Here $\mathcal{N}_j$ is the set of demonstration tracks whose start points lie nearest to $\mathbf{u}_j$ in canonical coordinates, and $w_{ij}$ are normalized inverse-distance weights. The matrix $\mathbf{A} = \mathbf{R}_l \, \mathrm{diag}(s_1, s_2, s_3) \, \mathbf{R}_d^\top$ carries a displacement from the demonstrated object's frame to the new object's frame. Here $\mathbf{R}_d$ and $\mathbf{R}_l$ are the rotation matrices of the two object frames, $s_1$ and $s_2$ are the ratios of the new to the demonstrated extents, and $s_3$, the same ratio taken along the direction in which the demonstrated object moved, scales vertical displacements so that parts that travel farther also rise proportionally higher.

For a rigid motion relative to a target or a scene location, the demonstrated motion is summarized by a centroid path $\mathbf{g}(t)$ and a rotation $\mathbf{R}(t)$, fitted per frame by Kabsch alignment of the moving tracks. Two transformations carry it into the new scene. $T_o$ turns it by $\mathbf{R}_f$ and moves its start onto the centroid $\bar{\mathbf{q}}$ of the new object. $T_\tau$ turns it likewise, scales it horizontally by the ratio of target sizes, and moves the centroid of the demonstrated target onto that of the new one. Both also rescale heights, at the start and end of the path respectively, so the highest point of the demonstrated path reaches height $h$ that clears the higher of the new target and the surface the object starts on by the demonstrated margin. Here $\mathbf{R}_f$ is the rotation about the vertical that turns the heading from the demonstrated object to its target into the new one. The new object then moves as
\begin{equation}
\begin{gathered}
\hat{\mathbf{g}}(t) = \big(\mathbf{I}-\boldsymbol{\Lambda}(t)\big)\, T_o\big(\mathbf{g}(t)\big) + \boldsymbol{\Lambda}(t)\, T_\tau\big(\mathbf{g}(t)\big), \\
\mathbf{q}_j(t) = \hat{\mathbf{g}}(t) + \mathbf{R}_f \mathbf{R}(t) \mathbf{R}_f^\top \big(\mathbf{q}_j - \bar{\mathbf{q}}\big)
\end{gathered}
\label{eq:rigid}
\end{equation}
where $\boldsymbol{\Lambda}(t) = \mathrm{diag}\big(\alpha(t), \alpha(t), \sigma(t)\big)$ weights the two horizontal axes and the vertical. The weight $\alpha(t)$ grows from 0 to 1 with the distance travelled along the demonstrated path, slowly near both ends, and $\sigma(t)$ switches from 0 to 1 at the demonstrated highest point, where both transformations reach $h$. The object thus leaves and rises as the demonstrated one did from its start, and descends and arrives as it did at its target.

During execution, TAPIP3D tracks the points $\mathbf{q}_j$ from the new-scene frame on which the flow was transferred, so that each tracked point keeps its transferred trajectory $\mathbf{q}_j(t)$. It is run on sliding windows of the incoming RGB-D frames, each window querying every point at its last visible position. A point that is not visible moves with its neighbours instead, which gives the current positions $\mathbf{x}_j$. The progress $t^\ast$ is the frame of the transferred flow that minimises the mean distance $\|\mathbf{x}_j - \mathbf{q}_j(t)\|$ over the points. It is searched forward from its previous value, taking the latest frame within 1~cm of the minimum, so that a resting object is already guided into the motion that follows. For the next $H$ frames, $t = t^\ast, \dots, t^\ast + H$, each point is guided along
\begin{equation}
\begin{gathered}
\boldsymbol{\gamma}_j(t) = \mathbf{q}_j(t) + w(t)\,\big(\mathbf{x}_j - \mathbf{q}_j(t^\ast)\big) \\
w(t) = \big(\max\{0,\; 1 - 2(t - t^\ast)/H\}\big)^2
\end{gathered}
\label{eq:guidance}
\end{equation}
so the guidance starts at the current position and rejoins the transferred flow smoothly halfway through. The guidance $\boldsymbol{\gamma}_j$ of all points, sampled at evenly spaced frames, is the input to our model.

\subsection{O2RFlow}
\label{sec: O2RFlow}

We model the object-flow to robot-flow (3D motion of gripper surface points) mapping with a Point Transformer \cite{PTv3} backbone, which \cite{PointWorld} showed to be effective for action-conditioned flow prediction on point clouds. We apply the same backbone to the inverse problem. The input is a single point cloud formed by concatenating the current gripper points with the object flow over a fixed horizon $H$. Per-point color and surface normal are linearly projected to the feature space, augmented with learnable temporal and robot tokens, and passed through the backbone. Output features of the gripper points are decoded by a dynamics head into 3D displacements from their initial positions over the same horizon $H$. The model is trained with an MSE loss on these displacements.

\begin{figure}[t]
    \centering
    \includegraphics[width=\columnwidth]{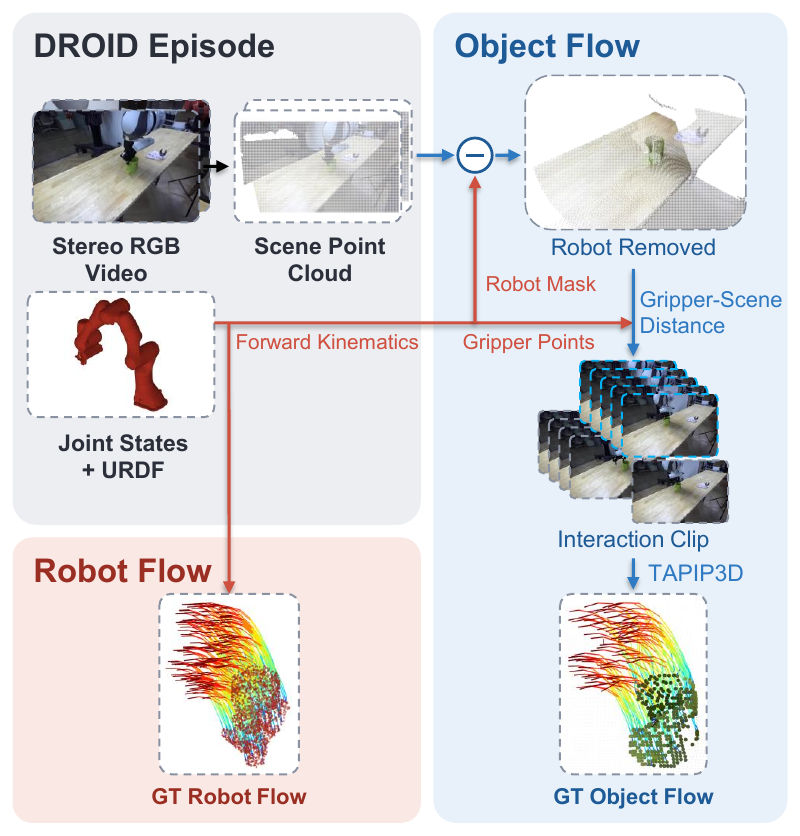}
    \caption{\textbf{Supervision data.} Each episode's stereo RGB video is lifted to a scene point cloud, and forward kinematics on the recorded joint states and URDF yields a robot mask and gripper surface points. Removing the robot and thresholding the gripper-to-scene distance selects interaction clips, on which TAPIP3D provides the ground-truth object flow. The ground-truth robot flow is the gripper points propagated by forward kinematics over the same clip.}
    \label{fig: supervision data}
\end{figure}

\paragraph{Supervision data.}
We use 10k DROID \cite{droid} episodes covering place, open, close, pour, wipe, and fold. Depth for both external views is estimated with FoundationStereo \cite{FoundationStereo} and fused into a per-frame scene point cloud using the camera extrinsics released in PointWorld-DROID \cite{PointWorld}, with robot points removed via the URDF and recorded joint states. Episodes are trimmed to interaction clips by thresholding the gripper-to-scene distance, so that supervision focuses on robot-object interaction. For each clip, TAPIP3D \cite{tapip3d} provides 3D scene flow over sliding windows of $H$ frames, from which robot-attributed tracks are again removed using the URDF, yielding the ground-truth object flow. The corresponding robot flow is obtained by sampling points on the gripper URDF and propagating them with forward kinematics. See Fig.~\ref{fig: supervision data}.   

\subsection{Robot-flow to Robot-actions}
\label{sec: Robot-flow to Robot-actions}

The gripper pose is recovered from the predicted robot flow through rigid registration. At each timestep, the predicted gripper points are aligned with their corresponding canonical URDF points by solving

\begin{equation}
(\hat{\mathbf{R}}_{t},\hat{\mathbf{t}}_{t})
=
\operatorname*{arg\,min}_{\mathbf{R}\in SO(3),\,\mathbf{t}\in\mathbb{R}^{3}}
\sum_{i=1}^{N}
\left\|
\mathbf{R}\mathbf{p}_{i}
+\mathbf{t}
-\hat{\mathbf{p}}_{i,t}
\right\|_{2}^{2}
\end{equation}

This alignment is computed in closed form using the Kabsch algorithm, yielding the gripper-base rotation \(\hat{\mathbf R}_t\) and translation \(\hat{\mathbf t}_t\). Thus, gripper pose reconstruction is a geometric post-processing step rather than a separately learned prediction head.
\begin{figure*}[t]
    \centering
    \includegraphics[width=\textwidth]{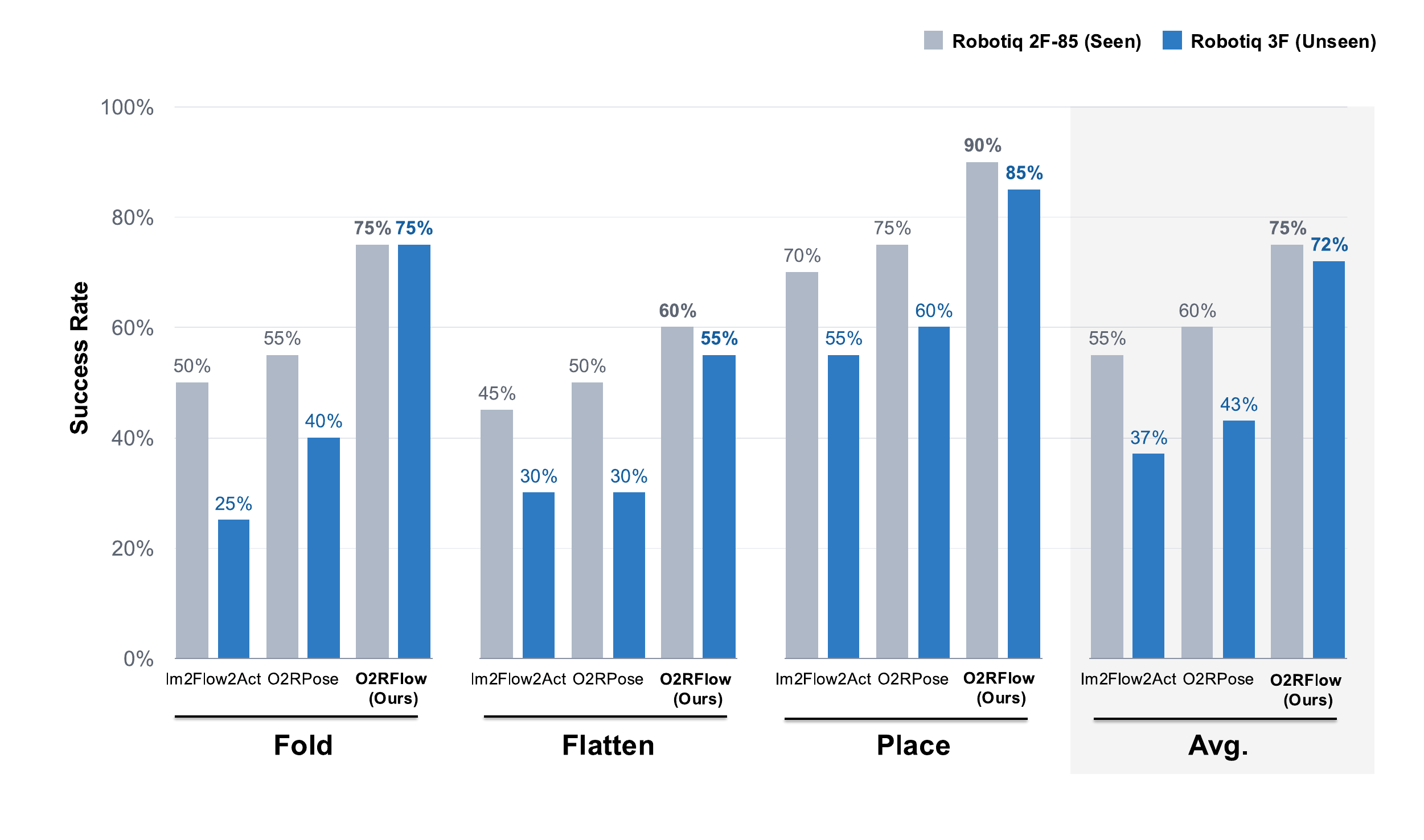}
    \caption{\textbf{Cross-Gripper Generalization.} Model Performance on Seen vs. Unseen Grippers. Success rate over 20 trials per task.}
    \label{fig: ablation}
\end{figure*}

\section{Experiments}

Our experiments test three hypotheses. (H1) Pairing our flow transfer pipeline with a flow-conditioned executor yields a one-shot imitator that outperforms existing one-shot methods. (H2) Given the same transferred object flow, O2RFlow executes it more reliably than existing flow executors, whether they fit a rigid transform or learn actions directly. (H3) Predicting robot flow from object flow, rather than robot actions, degrades less when the embodiment at test time differs from the one in training.

\paragraph{Tasks and setup.}
We evaluate the success rate of all methods across five tasks, fold, flatten, place, open, and stack, each specified by a single RGB-D video of a human performing the task. O2RFlow is trained on our subset of DROID \cite{droid}, collected with a Franka arm and a Robotiq 2F-85 gripper. All tasks except stack appear in training, and we test on unseen objects. We run evaluations on an UR10 with a seen Robotiq 2F gripper and an unseen Robotiq 3F gripper. We run 20 trials per task with randomized object identities and placements. A trial succeeds when most of the tracked object points end close to the final positions given by the transferred flow. 

\subsection{One-shot imitation from a human video}

We compare the success rate of O2RFlow against two families of baselines on a UR10 with a Robotiq 3F gripper (Table~\ref{tab:main}). The first are one-shot methods that transfer structure extracted from the demonstration. HRT1 \cite{HRT1} retargets the hand trajectory and SeeDo \cite{SeeDo} parses the video into a pick-and-place plan with a VLM, for which we use Claude Opus 5.5, and we faithfully reproduce both of their grasping pipelines. The second are flow executors, which all receive the object flow transferred by our pipeline (Sec.~\ref{sec: Flow Transfer from Human demo}) and, like O2RFlow, grasp with GraspGen \cite{graspgen} prompted on the manipulated object in the current scene. The rigid executor shared by GeneralFlow \cite{GeneralFlow} and NovaFlow \cite{NovaFlow} fits a rigid transform to the flow and moves the gripper with it. We follow GeneralFlow's variant, which transfers the relative rigid motion of points near the grasp. NovaFlow additionally handles deformables with MPC over a PhysTwin \cite{PhysTwin} model that needs three RGB-D views, which our monocular setting rules out. Im2Flow2Act \cite{Im2Flow2Act} receives the 2D projection of the same flow and its flow-conditioned policy is trained on our data, representing learned executors that predict robot actions directly. O2RPose shares O2RFlow's architecture, inputs and training data, with the output head replaced by 9D pose regression \cite{9Dpose}, isolating the choice of output representation.

\begin{figure}[t]
    \centering
    \includegraphics[width=\columnwidth]{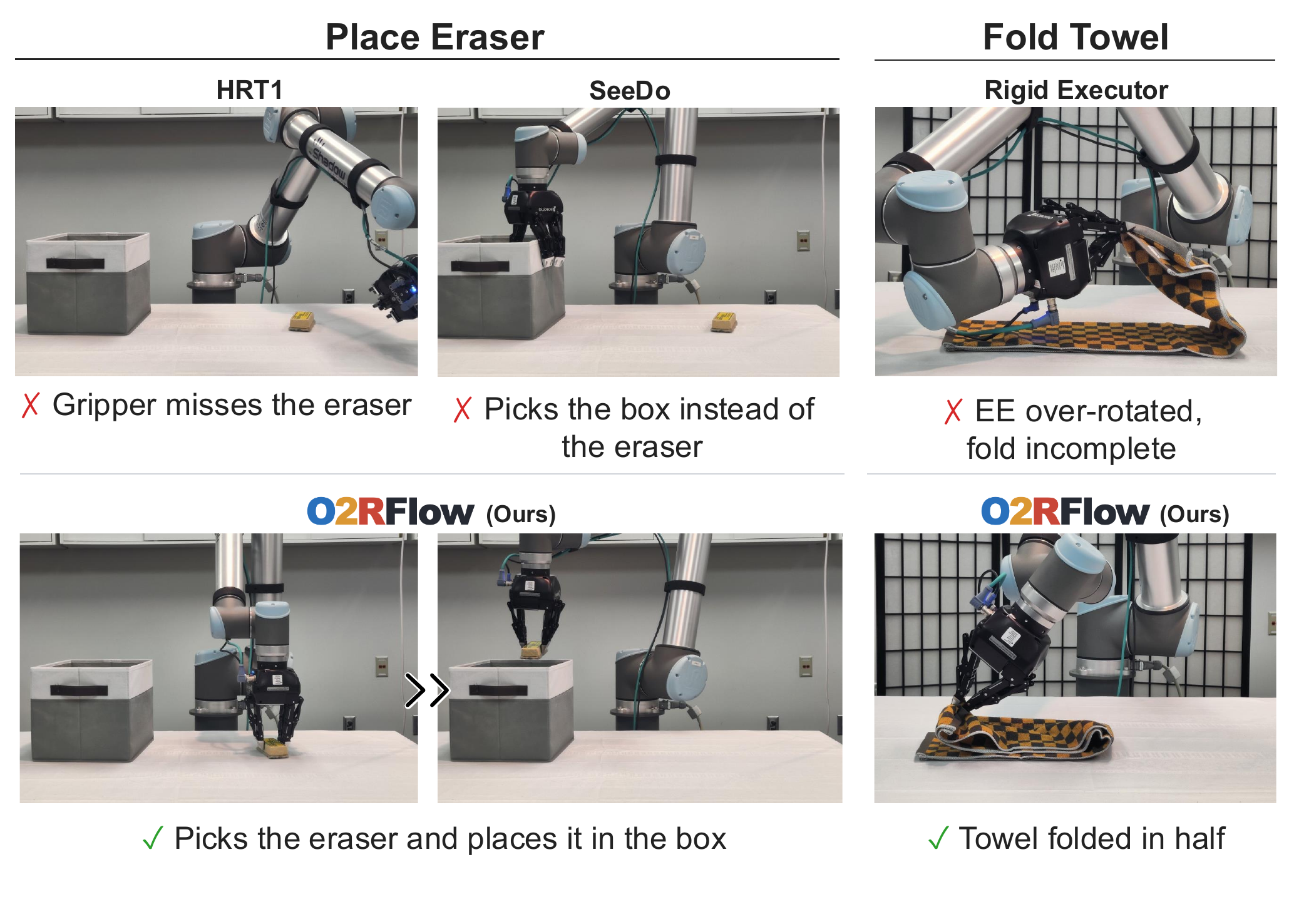}
    \caption{\textbf{Failure cases of baselines.} Left: on Place, HRT1's retargeted hand trajectory misses the eraser and SeeDo's VLM plan selects the box, while O2RFlow picks the eraser and places it in the box. Right: on Fold, the rigid executor's fit over-rotates the end-effector and leaves the fold incomplete, while O2RFlow folds the towel in half.}
    \label{fig: failure cases}
\end{figure}

O2RFlow attains the highest success on every task. The one-shot baselines fail on Fold and Flatten by design, since both assume the object moves rigidly with the hand, but they also prove fragile to scene changes. HRT1 tolerates changes in object location but not in object identity or distractors, and SeeDo transfers its plan by object name with no correspondence step, so in Fig.~\ref{fig: failure cases} HRT1's pose estimate drifts and the gripper misses the eraser while SeeDo grasps the box instead. The rigid executor is strong on Place, where the rigid assumption holds, but keeps the gripper locked to a rigid fit of the flow on deformable tasks, which introduces unnecessary motion. In Fig.~\ref{fig: failure cases} it over-rotates the end-effector and would strike the table before completing the fold. Its partial success on Flatten comes from rope trials where straightening is close to a pure translation of the grasped end. A breakdown of failed trials by cause (Tab.~\ref{tab: supp failures}) supports these observations. Transfer errors cause 33 and 39 of the 100 trials of HRT1 and SeeDo to fail, whereas no flow-based method fails in transfer. The rigid executor incurs 22 collisions against 4 for O2RFlow. Im2Flow2Act and O2RPose, which learn actions directly, trail O2RFlow on every task under the unseen gripper, a gap we examine in Sec.~\ref{sec: Ablation on action representation and embodiment transfer}. O2RFlow avoids both failure modes because it neither re-identifies objects by name nor constrains the gripper to the object's rigid motion, and the single model it uses was never trained on this robot.

\begin{table}[t]
\centering
\caption{One-shot imitation on a UR10 with a Robotiq 3F gripper from a single human RGB-D demonstration. Success rate over 20 trials per task. All methods receive the same extracted object flow where applicable. Stack is unseen in training.}
\label{tab:main}
\footnotesize
\setlength{\tabcolsep}{3.5pt}
\resizebox{\columnwidth}{!}{%
\begin{tabular}{@{}llccccc>{\columncolor{gray!12}}c@{}}
\toprule
Method & Input & Fold & Flatten & Place & Open & Stack & Avg. \\
\midrule
HRT1 \cite{HRT1}               & hand traj. & 0\% & 0\% & 55\% & 15\% & 10\% & 16\% \\
SeeDo \cite{SeeDo}             & VLM Plan  & 0\% & 0\% & 40\% & 15\% & 10\% & 13\% \\
Im2Flow2Act \cite{Im2Flow2Act} & 2D flow    & 25\% & 30\% & 55\% & 40\% & 5\% & 31\% \\
Rigid executor \cite{GeneralFlow, NovaFlow}       & 3D flow    & 10\% & 30\% & 80\% & 55\% & 25\% & 40\% \\
\midrule
O2RPose                   & 3D flow    & 40\% & 30\% & 60\% & 40\% & 10\% & 36\% \\
\textbf{O2RFlow}               & 3D flow    & \textbf{75\%} & \textbf{55\%} & \textbf{85\%} & \textbf{80\%} & \textbf{50\%} & \textbf{69\%} \\
\bottomrule
\end{tabular}}
\end{table}

\subsection{Ablation on action representation and embodiment transfer}
\label{sec: Ablation on action representation and embodiment transfer}

\begin{figure}[t]
    \centering
    \includegraphics[width=\columnwidth]{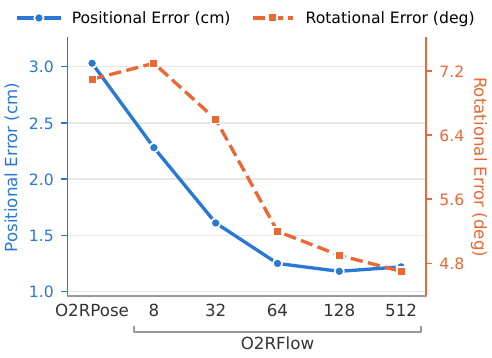}
    \caption{\textbf{Action representation.} Positional and rotational error of gripper poses on held-out DROID clips. O2RPose regresses the pose directly, while O2RFlow recovers it from predicted flow on $N$ gripper surface points by Kabsch alignment. Flow outperforms regression already at $N{=}8$ and improves with more points. We use $N{=}64$.}
    \label{fig: action representation}
\end{figure}

Table~\ref{tab:main} evaluates every method on an unseen gripper, so it cannot separate the cost of the output representation from the cost of transfer. We therefore repeat Fold, Flatten and Place with a Robotiq 2F-85 mounted on the UR10, matching the training gripper, and compare against the 3F results (Fig.~\ref{fig: ablation}). All three methods receive the same transferred object flow and GraspGen grasps as before. Im2Flow2Act has no input through which to observe the gripper, while O2RPose receives the same gripper geometry as O2RFlow, so the comparison distinguishes the effect of geometry conditioning from the effect of predicting flow rather than poses. To examine the output representation on its own, we also measure the pose error of O2RFlow on held-out DROID episodes as the number of gripper surface points is varied, with poses recovered from the predicted flow by Kabsch alignment, and compare it to O2RPose (Fig.~\ref{fig: action representation}).

On the seen gripper, O2RFlow already attains the highest success rate (Fig.~\ref{fig: ablation}), so the representation helps even without an embodiment gap. When the gripper changes to the unseen one, the average success rate of O2RFlow drops by only 3\% in absolute terms, while that of Im2Flow2Act and O2RPose drops by 18\% and 17\%, respectively. O2RPose's success rate also drops on the Place task, although the object motion there is rigid and should not depend on the gripper. A likely explanation is that, although both models receive the 3F gripper surface points, O2RPose must map them to the wrist frame it regresses, a relation it has only ever seen for one gripper and could memorize rather than learn from geometry. O2RFlow's outputs are displacements attached to the input points themselves, so the prediction is expressed in the coordinates of whatever gripper it is given, and the wrist pose follows from the robot model through Kabsch alignment rather than from the network. Fig.~\ref{fig: action representation} shows that flow is also the more accurate output on the training gripper. With only eight gripper points, Kabsch-fitted poses from predicted flow already have lower positional error than direct regression, and both positional and rotational error fall steadily up to 64 points before saturating, so we use 64 points in all experiments. These results are consistent with dense flow being an easier learning target than pose.
\section{Conclusion}

We presented O2RFlow, a model that predicts robot flow from object flow and recovers executable actions by inverse kinematics, together with a pipeline that transfers the object flow of a single human demonstration to a new scene. The combined system performs one-shot imitation under changes in object identity, object location and background distractors, and handles rigid, articulated and deformable objects within a single pipeline. To our knowledge, it is the first one-shot method from human demonstration to do so without paired human-robot data. Trained once on DROID dataset, O2RFlow runs on a UR10 with a Robotiq 3F gripper, an arm and gripper absent from training, and generalizes to a task not seen during training. It outperforms direct pose regression even on the training gripper, and the gap widens when the gripper changes. Predicting how the robot's surface moves, rather than its pose, therefore appears to generalize better across embodiments.

\paragraph{Limitations and future work.} O2RFlow is scoped to post-grasp execution, with the grasp supplied by an off-the-shelf proposer, because reaching and grasping are not always fully specified by short-horizon object flow. Longer flow context or language conditioning could let the model predict the approach as well. We also restrict evaluation to short-horizon tasks, which could be extended by decomposing a long demonstration into sub-tasks. Finally, cross-embodiment transfer is shown for two grippers on one arm, and we plan to evaluate on further embodiments, in particular dexterous hands and bimanual setups.
{
    \small
    \bibliographystyle{ieeenat_fullname}
    \bibliography{main}

@String(CVPR= {IEEE Conf. Comput. Vis. Pattern Recog.})

@String(ICCV= {Int. Conf. Comput. Vis.})

@String(ECCV= {Eur. Conf. Comput. Vis.})

@String(AAAI = {AAAI})

@String(VR   = {Vis. Res.})

@String(CVPR  = {CVPR})

@String(ICCV  = {ICCV})

@String(ECCV  = {ECCV})

@InProceedings{RT2,
  title = 	 {{RT-2}: Vision-Language-Action Models Transfer Web Knowledge to Robotic Control},
  author =       {Zitkovich, Brianna and Yu, Tianhe and Xu, Sichun and Xu, Peng and Xiao, Ted and Xia, Fei and Wu, Jialin and Wohlhart, Paul and Welker, Stefan and Wahid, Ayzaan and Vuong, Quan and Vanhoucke, Vincent and Tran, Huong and Soricut, Radu and Singh, Anikait and Singh, Jaspiar and Sermanet, Pierre and Sanketi, Pannag R. and Salazar, Grecia and Ryoo, Michael S. and Reymann, Krista and Rao, Kanishka and Pertsch, Karl and Mordatch, Igor and Michalewski, Henryk and Lu, Yao and Levine, Sergey and Lee, Lisa and Lee, Tsang-Wei Edward and Leal, Isabel and Kuang, Yuheng and Kalashnikov, Dmitry and Julian, Ryan and Joshi, Nikhil J. and Irpan, Alex and Ichter, Brian and Hsu, Jasmine and Herzog, Alexander and Hausman, Karol and Gopalakrishnan, Keerthana and Fu, Chuyuan and Florence, Pete and Finn, Chelsea and Dubey, Kumar Avinava and Driess, Danny and Ding, Tianli and Choromanski, Krzysztof Marcin and Chen, Xi and Chebotar, Yevgen and Carbajal, Justice and Brown, Noah and Brohan, Anthony and Arenas, Montserrat Gonzalez and Han, Kehang},
  booktitle = 	 {Proceedings of The 7th Conference on Robot Learning},
  pages = 	 {2165--2183},
  year = 	 {2023},
  editor = 	 {Tan, Jie and Toussaint, Marc and Darvish, Kourosh},
  volume = 	 {229},
  series = 	 {Proceedings of Machine Learning Research},
  month = 	 {06--09 Nov},
  publisher =    {PMLR},
  url = 	 {https://proceedings.mlr.press/v229/zitkovich23a.html}
}

@INPROCEEDINGS{Octo,
    AUTHOR    = {Dibya Ghosh AND Homer Rich Walke AND Karl Pertsch AND Kevin Black AND Oier Mees AND Sudeep Dasari AND Joey Hejna AND Tobias Kreiman AND Charles Xu AND Jianlan Luo AND You Liang Tan AND Lawrence Yunliang Chen AND Quan Vuong AND Ted Xiao AND Pannag R Sanketi AND Dorsa Sadigh AND Chelsea Finn AND Sergey Levine},
    TITLE     = {{Octo: An Open-Source Generalist Robot Policy}},
    BOOKTITLE = {Proceedings of Robotics: Science and Systems},
    YEAR      = {2024},
    ADDRESS   = {Delft, Netherlands},
    MONTH     = {July},
    DOI       = {10.15607/RSS.2024.XX.090}
}

@InProceedings{OpenVLA,
  title = 	 {{OpenVLA}: An Open-Source Vision-Language-Action Model},
  author =       {Kim, Moo Jin and Pertsch, Karl and Karamcheti, Siddharth and Xiao, Ted and Balakrishna, Ashwin and Nair, Suraj and Rafailov, Rafael and Foster, Ethan P and Sanketi, Pannag R and Vuong, Quan and Kollar, Thomas and Burchfiel, Benjamin and Tedrake, Russ and Sadigh, Dorsa and Levine, Sergey and Liang, Percy and Finn, Chelsea},
  booktitle = 	 {Proceedings of The 8th Conference on Robot Learning},
  pages = 	 {2679--2713},
  year = 	 {2024},
  editor = 	 {Agrawal, Pulkit and Kroemer, Oliver and Burgard, Wolfram},
  volume = 	 {270},
  series = 	 {Proceedings of Machine Learning Research},
  month = 	 {06--09 Nov},
  publisher =    {PMLR},
  url = 	 {https://proceedings.mlr.press/v270/kim25c.html}
}

@INPROCEEDINGS{pi0,
    AUTHOR    = {Kevin Black AND Noah Brown AND Danny Driess AND Adnan Esmail AND Michael Robert Equi AND Chelsea Finn AND Niccolo Fusai AND Lachy Groom AND Karol Hausman AND Brian Ichter AND Szymon Jakubczak AND Tim Jones AND Liyiming Ke AND Sergey Levine AND Adrian Li-Bell AND Mohith Mothukuri AND Suraj Nair AND Karl Pertsch AND Lucy Xiaoyang Shi AND Laura Smith AND James Tanner AND Quan Vuong AND Anna Walling AND Haohuan Wang AND Ury Zhilinsky},
    TITLE     = {{$\pi_0$: A Vision-Language-Action Flow Model for General Robot Control}},
    BOOKTITLE = {Proceedings of Robotics: Science and Systems},
    YEAR      = {2025},
    ADDRESS   = {LosAngeles, CA, USA},
    MONTH     = {June},
    DOI       = {10.15607/RSS.2025.XXI.010}
}

@InProceedings{pi05,
  title = 	 {$\pi_{0.5}$: a Vision-Language-Action Model with Open-World Generalization},
  author =       {Black, Kevin and Brown, Noah and Darpinian, James and Dhabalia, Karan and Driess, Danny and Esmail, Adnan and Equi, Michael Robert and Finn, Chelsea and Fusai, Niccolo and Galliker, Manuel Y. and Ghosh, Dibya and Groom, Lachy and Hausman, Karol and ichter, brian and Jakubczak, Szymon and Jones, Tim and Ke, Liyiming and LeBlanc, Devin and Levine, Sergey and Li-Bell, Adrian and Mothukuri, Mohith and Nair, Suraj and Pertsch, Karl and Ren, Allen Z. and Shi, Lucy Xiaoyang and Smith, Laura and Springenberg, Jost Tobias and Stachowicz, Kyle and Tanner, James and Vuong, Quan and Walke, Homer and Walling, Anna and Wang, Haohuan and Yu, Lili and Zhilinsky, Ury},
  booktitle = 	 {Proceedings of The 9th Conference on Robot Learning},
  pages = 	 {17--40},
  year = 	 {2025},
  editor = 	 {Lim, Joseph and Song, Shuran and Park, Hae-Won},
  volume = 	 {305},
  series = 	 {Proceedings of Machine Learning Research},
  month = 	 {27--30 Sep},
  publisher =    {PMLR},
  url = 	 {https://proceedings.mlr.press/v305/black25a.html}
}

@misc{GR00T,
      title={{GR00T N1}: An Open Foundation Model for Generalist Humanoid Robots},
      author={NVIDIA and Johan Bjorck and Fernando Castañeda and Nikita Cherniadev and Xingye Da and Runyu Ding and Linxi "Jim" Fan and Yu Fang and Dieter Fox and Fengyuan Hu and Spencer Huang and Joel Jang and Zhenyu Jiang and Jan Kautz and Kaushil Kundalia and Lawrence Lao and Zhiqi Li and Zongyu Lin and Kevin Lin and Guilin Liu and Edith Llontop and Loic Magne and Ajay Mandlekar and Avnish Narayan and Soroush Nasiriany and Scott Reed and You Liang Tan and Guanzhi Wang and Zu Wang and Jing Wang and Qi Wang and Jiannan Xiang and Yuqi Xie and Yinzhen Xu and Zhenjia Xu and Seonghyeon Ye and Zhiding Yu and Ao Zhang and Hao Zhang and Yizhou Zhao and Ruijie Zheng and Yuke Zhu},
      year={2025},
      eprint={2503.14734},
      archivePrefix={arXiv},
      primaryClass={cs.RO},
      url={https://arxiv.org/abs/2503.14734},
}

@misc{GeminiRobotics,
      title={{Gemini Robotics}: Bringing {AI} into the Physical World},
      author={Gemini Robotics Team and Saminda Abeyruwan and Joshua Ainslie and Jean-Baptiste Alayrac and Montserrat Gonzalez Arenas and Travis Armstrong and Ashwin Balakrishna and Robert Baruch and Maria Bauza and Michiel Blokzijl and Steven Bohez and Konstantinos Bousmalis and Anthony Brohan and Thomas Buschmann and Arunkumar Byravan and Serkan Cabi and Ken Caluwaerts and Federico Casarini and Oscar Chang and Jose Enrique Chen and Xi Chen and Hao-Tien Lewis Chiang and Krzysztof Choromanski and David D'Ambrosio and Sudeep Dasari and Todor Davchev and Coline Devin and Norman Di Palo and Tianli Ding and Adil Dostmohamed and Danny Driess and Yilun Du and Debidatta Dwibedi and Michael Elabd and Claudio Fantacci and Cody Fong and Erik Frey and Chuyuan Fu and Marissa Giustina and Keerthana Gopalakrishnan and Laura Graesser and Leonard Hasenclever and Nicolas Heess and Brandon Hernaez and Alexander Herzog and R. Alex Hofer and Jan Humplik and Atil Iscen and Mithun George Jacob and Deepali Jain and Ryan Julian and Dmitry Kalashnikov and M. Emre Karagozler and Stefani Karp and Chase Kew and Jerad Kirkland and Sean Kirmani and Yuheng Kuang and Thomas Lampe and Antoine Laurens and Isabel Leal and Alex X. Lee and Tsang-Wei Edward Lee and Jacky Liang and Yixin Lin and Sharath Maddineni and Anirudha Majumdar and Assaf Hurwitz Michaely and Robert Moreno and Michael Neunert and Francesco Nori and Carolina Parada and Emilio Parisotto and Peter Pastor and Acorn Pooley and Kanishka Rao and Krista Reymann and Dorsa Sadigh and Stefano Saliceti and Pannag Sanketi and Pierre Sermanet and Dhruv Shah and Mohit Sharma and Kathryn Shea and Charles Shu and Vikas Sindhwani and Sumeet Singh and Radu Soricut and Jost Tobias Springenberg and Rachel Sterneck and Razvan Surdulescu and Jie Tan and Jonathan Tompson and Vincent Vanhoucke and Jake Varley and Grace Vesom and Giulia Vezzani and Oriol Vinyals and Ayzaan Wahid and Stefan Welker and Paul Wohlhart and Fei Xia and Ted Xiao and Annie Xie and Jinyu Xie and Peng Xu and Sichun Xu and Ying Xu and Zhuo Xu and Yuxiang Yang and Rui Yao and Sergey Yaroshenko and Wenhao Yu and Wentao Yuan and Jingwei Zhang and Tingnan Zhang and Allan Zhou and Yuxiang Zhou},
      year={2025},
      eprint={2503.20020},
      archivePrefix={arXiv},
      primaryClass={cs.RO},
      url={https://arxiv.org/abs/2503.20020},
}

@InProceedings{PointPolicy,
  title = 	 {Point Policy: Unifying Observations and Actions with Key Points for Robot Manipulation},
  author =       {Haldar, Siddhant and Pinto, Lerrel},
  booktitle = 	 {Proceedings of The 9th Conference on Robot Learning},
  pages = 	 {1825--1846},
  year = 	 {2025},
  editor = 	 {Lim, Joseph and Song, Shuran and Park, Hae-Won},
  volume = 	 {305},
  series = 	 {Proceedings of Machine Learning Research},
  month = 	 {27--30 Sep},
  publisher =    {PMLR},
  url = 	 {https://proceedings.mlr.press/v305/haldar25a.html}
}

@misc{EgoZero,
      title={{EgoZero}: Robot Learning from Smart Glasses},
      author={Vincent Liu and Ademi Adeniji and Haotian Zhan and Siddhant Haldar and Raunaq Bhirangi and Pieter Abbeel and Lerrel Pinto},
      year={2025},
      eprint={2505.20290},
      archivePrefix={arXiv},
      primaryClass={cs.RO},
      url={https://arxiv.org/abs/2505.20290},
}

@misc{HumanEgo,
      title={{HumanEgo}: Zero-Shot Robot Learning from Minutes of Human Egocentric Videos},
      author={Zhi Wang and Botao He and Kelin Yu and Seungjae Lee and Ruohan Gao and Furong Huang and Yiannis Aloimonos},
      year={2026},
      eprint={2605.24934},
      archivePrefix={arXiv},
      primaryClass={cs.RO},
      url={https://arxiv.org/abs/2605.24934},
}

@InProceedings{TraceGen,
    author    = {Lee, Seungjae and Jung, Yoonkyo and Chun, Inkook and Lee, Yao-Chih and Cai, Zikui and Huang, Hongjia and Talreja, Aayush and Dao, Tan and Liang, Yongyuan and Huang, Jia-Bin and Huang, Furong},
    title     = {{TraceGen}: World Modeling in {3D} Trace Space Enables Learning from Cross-Embodiment Videos},
    booktitle = {Proceedings of the IEEE/CVF Conference on Computer Vision and Pattern Recognition (CVPR)},
    month     = {June},
    year      = {2026},
    pages     = {20721-20731}
}

@INPROCEEDINGS{DITTO,
  author={Heppert, Nick and Argus, Max and Welschehold, Tim and Brox, Thomas and Valada, Abhinav},
  booktitle={2024 IEEE/RSJ International Conference on Intelligent Robots and Systems (IROS)},
  title={{DITTO}: Demonstration Imitation by Trajectory Transformation},
  year={2024},
  volume={},
  number={},
  pages={7565-7572},
  doi={10.1109/IROS58592.2024.10801982}}

@INPROCEEDINGS{YOTO,
    AUTHOR    = {Huayi Zhou AND Ruixiang Wang AND Yunxin Tai AND Yueci Deng AND Guiliang Liu AND Kui Jia},
    TITLE     = {{You Only Teach Once: Learn One-Shot Bimanual Robotic Manipulation from Video Demonstrations}},
    BOOKTITLE = {Proceedings of Robotics: Science and Systems},
    YEAR      = {2025},
    ADDRESS   = {LosAngeles, CA, USA},
    MONTH     = {June},
    DOI       = {10.15607/RSS.2025.XXI.149}
}

@Article{ORION,
author="Zhu, Yifeng
and Lim, Arisrei
and Stone, Peter
and Zhu, Yuke",
title="Vision-based manipulation from single human video with open-world object graphs",
journal="Autonomous Robots",
year="2026",
month="May",
day="08",
volume="50",
number="2",
pages="27",
issn="1573-7527",
doi="10.1007/s10514-026-10253-8",
url="https://doi.org/10.1007/s10514-026-10253-8"
}

@INPROCEEDINGS{SeeDo,
  author={Wang, Beichen and Zhang, Juexiao and Dong, Shuwen and Fang, Irving and Feng, Chen},
  booktitle={2025 IEEE/RSJ International Conference on Intelligent Robots and Systems (IROS)},
  title={{VLM} See, Robot Do: Human Demo Video to Robot Action Plan via Vision Language Model},
  year={2025},
  volume={},
  number={},
  pages={17215-17222},
  doi={10.1109/IROS60139.2025.11246682}}

@ARTICLE{HRT1,
  author={Allu, Sai Haneesh and P, Jishnu Jaykumar and Khargonkar, Ninad and Summers, Tyler and Yao, Jian and Xiang, Yu},
  journal={IEEE Robotics and Automation Letters},
  title={{HRT1}: One-Shot Human-to-Robot Trajectory Transfer for Mobile Manipulation},
  year={2026},
  volume={11},
  number={12},
  pages={15116-15123},
  doi={10.1109/LRA.2026.3749519}}

@InProceedings{OKAMI,
  title = 	 {{OKAMI}: Teaching Humanoid Robots Manipulation Skills through Single Video Imitation},
  author =       {Li, Jinhan and Zhu, Yifeng and Xie, Yuqi and Jiang, Zhenyu and Seo, Mingyo and Pavlakos, Georgios and Zhu, Yuke},
  booktitle = 	 {Proceedings of The 8th Conference on Robot Learning},
  pages = 	 {299--317},
  year = 	 {2024},
  editor = 	 {Agrawal, Pulkit and Kroemer, Oliver and Burgard, Wolfram},
  volume = 	 {270},
  series = 	 {Proceedings of Machine Learning Research},
  month = 	 {06--09 Nov},
  publisher =    {PMLR},
  url = 	 {https://proceedings.mlr.press/v270/li25a.html}
}

@InProceedings{MimicFunc,
  title = 	 {{MimicFunc}: Imitating Tool Manipulation from a Single Human Video via Functional Correspondence},
  author =       {Tang, Chao and Xiao, Anxing and Deng, Yuhong and Hu, Tianrun and Dong, Wenlong and Zhang, Hanbo and Hsu, David and Zhang, Hong},
  booktitle = 	 {Proceedings of The 9th Conference on Robot Learning},
  pages = 	 {4473--4492},
  year = 	 {2025},
  editor = 	 {Lim, Joseph and Song, Shuran and Park, Hae-Won},
  volume = 	 {305},
  series = 	 {Proceedings of Machine Learning Research},
  month = 	 {27--30 Sep},
  publisher =    {PMLR},
  url = 	 {https://proceedings.mlr.press/v305/tang25a.html}
}

@misc{SuperMimic,
      title={From Watch to Imagine: Steering Long-horizon Manipulation via Human Demonstration and Future Envisionment},
      author={Ke Ye and Jiaming Zhou and Yuanfeng Qiu and Jiayi Liu and Shihui Zhou and Kun-Yu Lin and Junwei Liang},
      year={2025},
      eprint={2509.22205},
      archivePrefix={arXiv},
      primaryClass={cs.RO},
      url={https://arxiv.org/abs/2509.22205},
}

@INPROCEEDINGS{ATM,
    AUTHOR    = {Chuan Wen AND Xingyu Lin AND John Ian Reyes So AND Kai Chen AND Qi Dou AND Yang Gao AND Pieter Abbeel},
    TITLE     = {{Any-point Trajectory Modeling for Policy Learning}},
    BOOKTITLE = {Proceedings of Robotics: Science and Systems},
    YEAR      = {2024},
    ADDRESS   = {Delft, Netherlands},
    MONTH     = {July},
    DOI       = {10.15607/RSS.2024.XX.092}
}

@InProceedings{Im2Flow2Act,
  title = 	 {Flow as the Cross-domain Manipulation Interface},
  author =       {Xu, Mengda and Xu, Zhenjia and Xu, Yinghao and Chi, Cheng and Wetzstein, Gordon and Veloso, Manuela and Song, Shuran},
  booktitle = 	 {Proceedings of The 8th Conference on Robot Learning},
  pages = 	 {2475--2499},
  year = 	 {2024},
  editor = 	 {Agrawal, Pulkit and Kroemer, Oliver and Burgard, Wolfram},
  volume = 	 {270},
  series = 	 {Proceedings of Machine Learning Research},
  month = 	 {06--09 Nov},
  publisher =    {PMLR},
  url = 	 {https://proceedings.mlr.press/v270/xu25a.html}
}

@InProceedings{GeneralFlow,
  title = 	 {General Flow as Foundation Affordance for Scalable Robot Learning},
  author =       {Yuan, Chengbo and Wen, Chuan and Zhang, Tong and Gao, Yang},
  booktitle = 	 {Proceedings of The 8th Conference on Robot Learning},
  pages = 	 {1541--1566},
  year = 	 {2024},
  editor = 	 {Agrawal, Pulkit and Kroemer, Oliver and Burgard, Wolfram},
  volume = 	 {270},
  series = 	 {Proceedings of Machine Learning Research},
  month = 	 {06--09 Nov},
  publisher =    {PMLR},
  url = 	 {https://proceedings.mlr.press/v270/yuan25a.html}
}

@misc{FlowAsFlow,
      title={Flow as Flow: Modeling Robot Velocity Fields as Probability Velocity Fields for Flow-Based Object Manipulation},
      author={Koki Seno and Daichi Yashima and Yusuke Takagi and Kento Tokura and Komei Sugiura},
      year={2026},
      eprint={2606.23090},
      archivePrefix={arXiv},
      primaryClass={cs.RO},
      url={https://arxiv.org/abs/2606.23090},
}

@InProceedings{Track2Act,
author="Bharadhwaj, Homanga
and Mottaghi, Roozbeh
and Gupta, Abhinav
and Tulsiani, Shubham",
editor="Leonardis, Ale{\v{s}}
and Ricci, Elisa
and Roth, Stefan
and Russakovsky, Olga
and Sattler, Torsten
and Varol, G{\"u}l",
title="{Track2Act}: Predicting Point Tracks from Internet Videos Enables Generalizable Robot Manipulation",
booktitle="Computer Vision -- ECCV 2024",
year="2024",
publisher="Springer Nature Switzerland",
address="Cham",
pages="306--324",
isbn="978-3-031-73116-7"
}

@misc{3PointTr,
      title={{3PoinTr}: From Human Videos to Robot Policies with {3D} Point-Track Plans},
      author={Adam Hung and Bardienus Pieter Duisterhof and Jeffrey Ichnowski},
      year={2026},
      eprint={2603.08485},
      archivePrefix={arXiv},
      primaryClass={cs.RO},
      url={https://arxiv.org/abs/2603.08485},
}

@INPROCEEDINGS{AMPLIFY,
  author={Collins, Jeremy A. and Cheng, Loránd and Aneja, Kunal and Wilcox, Albert and Joffe, Benjamin and Garg, Animesh},
  booktitle={2026 IEEE International Conference on Robotics and Automation (ICRA)},
  title={Amplify: Actionless Motion Priors for Robot Learning from Videos},
  year={2026},
  volume={},
  number={},
  pages={6232-6239},
  doi={10.1109/ICRA57385.2026.11696671}}

@misc{3DFlowAction,
      title={{3DFlowAction}: Learning Cross-Embodiment Manipulation from {3D} Flow World Model},
      author={Hongyan Zhi and Peihao Chen and Siyuan Zhou and Yubo Dong and Quanxi Wu and Lei Han and Mingkui Tan},
      year={2025},
      eprint={2506.06199},
      archivePrefix={arXiv},
      primaryClass={cs.RO},
      url={https://arxiv.org/abs/2506.06199},
}

@INPROCEEDINGS{NovaFlow,
  author={Li, Hongyu and Sun, Lingfeng and Hu, Yafei and Ta, Duy and Barry, Jennifer and Konidaris, George and Fu, Jiahui},
  booktitle={2026 IEEE International Conference on Robotics and Automation (ICRA)},
  title={{NovaFlow}: Zero-Shot Manipulation via Actionable Flow from Generated Videos},
  year={2026},
  volume={},
  number={},
  pages={17177-17184},
  doi={10.1109/ICRA57385.2026.11696411}}

@INPROCEEDINGS{droid,
    AUTHOR    = {Alexander Khazatsky AND Karl Pertsch AND Suraj Nair AND Ashwin Balakrishna AND Sudeep Dasari AND Siddharth Karamcheti AND Soroush Nasiriany AND Mohan Kumar Srirama AND Lawrence Yunliang Chen AND Kirsty Ellis AND Peter David Fagan AND Joey Hejna AND Masha Itkina AND Marion Lepert AND Yecheng Jason Ma AND Patrick Tree Miller AND Jimmy Wu AND Suneel Belkhale AND Shivin Dass AND Huy Ha AND Arhan Jain AND Abraham Lee AND Youngwoon Lee AND Marius Memmel AND Sungjae Park AND Ilija Radosavovic AND Kaiyuan Wang AND Albert Zhan AND Kevin Black AND Cheng Chi AND Kyle Beltran Hatch AND Shan Lin AND Jingpei Lu AND Jean Mercat AND Abdul Rehman AND Pannag R Sanketi AND Archit Sharma AND Cody Simpson AND Quan Vuong AND Homer Rich Walke AND Blake Wulfe AND Ted Xiao AND Jonathan Heewon Yang AND Arefeh Yavary AND Tony Z. Zhao AND Christopher Agia AND Rohan Baijal AND Mateo Guaman Castro AND Daphne Chen AND Qiuyu Chen AND Trinity Chung AND Jaimyn Drake AND Ethan Paul Foster AND Jensen Gao AND David Antonio Herrera AND Minho Heo AND Kyle Hsu AND Jiaheng Hu AND Donovon Jackson AND Charlotte Le AND Yunshuang Li AND Roy Lin AND Zehan Ma AND Abhiram Maddukuri AND Suvir Mirchandani AND Daniel Morton AND Tony Nguyen AND Abigail O'Neill AND Rosario Scalise AND Derick Seale AND Victor Son AND Stephen Tian AND Emi Tran AND Andrew E. Wang AND Yilin Wu AND Annie Xie AND Jingyun Yang AND Patrick Yin AND Yunchu Zhang AND Osbert Bastani AND Glen Berseth AND Jeannette Bohg AND Ken Goldberg AND Abhinav Gupta AND Abhishek Gupta AND Dinesh Jayaraman AND Joseph J Lim AND Jitendra Malik AND Roberto Martín-Martín AND Subramanian Ramamoorthy AND Dorsa Sadigh AND Shuran Song AND Jiajun Wu AND Michael C. Yip AND Yuke Zhu AND Thomas Kollar AND Sergey Levine AND Chelsea Finn},
    TITLE     = {{DROID: A Large-Scale In-The-Wild Robot Manipulation Dataset}},
    BOOKTITLE = {Proceedings of Robotics: Science and Systems},
    YEAR      = {2024},
    ADDRESS   = {Delft, Netherlands},
    MONTH     = {July},
    DOI       = {10.15607/RSS.2024.XX.120}
}

@InProceedings{X-Sim,
  title = 	 {{X-Sim}: Cross-Embodiment Learning via Real-to-Sim-to-Real},
  author =       {Dan, Prithwish and Kedia, Kushal and Chao, Angela and Duan, Edward and Pace, Maximus Adrian and Ma, Wei-Chiu and Choudhury, Sanjiban},
  booktitle = 	 {Proceedings of The 9th Conference on Robot Learning},
  pages = 	 {816--833},
  year = 	 {2025},
  editor = 	 {Lim, Joseph and Song, Shuran and Park, Hae-Won},
  volume = 	 {305},
  series = 	 {Proceedings of Machine Learning Research},
  month = 	 {27--30 Sep},
  publisher =    {PMLR},
  url = 	 {https://proceedings.mlr.press/v305/dan25a.html}
}

@INPROCEEDINGS{Real2Gen,
  author={Heppert, Nick and Nguyen, Minh Quang and Valada, Abhinav},
  booktitle={2026 IEEE International Conference on Robotics and Automation (ICRA)},
  title={Scaling Single Human Demonstrations for Imitation Learning using Generative Foundational Models},
  year={2026},
  volume={},
  number={},
  pages={834-841},
  doi={10.1109/ICRA57385.2026.11697256}}

@InProceedings{Human2Sim2Robot,
  title = 	 {Crossing the Human-Robot Embodiment Gap with Sim-to-Real {RL} using One Human Demonstration},
  author =       {Lum, Tyler Ga Wei and Lee, Olivia Y. and Liu, Karen and Bohg, Jeannette},
  booktitle = 	 {Proceedings of The 9th Conference on Robot Learning},
  pages = 	 {4418--4441},
  year = 	 {2025},
  editor = 	 {Lim, Joseph and Song, Shuran and Park, Hae-Won},
  volume = 	 {305},
  series = 	 {Proceedings of Machine Learning Research},
  month = 	 {27--30 Sep},
  publisher =    {PMLR},
  url = 	 {https://proceedings.mlr.press/v305/lum25a.html}
}

@misc{Video2Sim2Real,
      title={{Video2Sim2Real}: Full-Stack Autonomous Dexterous Skill Acquisition from a Single Human Video},
      author={Yunhai Han and Jianuo Qiu and Linhao Bai and Ziyu Xiao and Zihang Zeng and Yangcen Liu and Zhaodong Yang and Shalin Jain and Wenrui Ma and Jiaqi Fu and Yuqian Zheng and Manisha Natarajan and Muhammad Zubair Irshad and Kenneth Shaw and Matthew Gombolay and Zsolt Kira and Harish Ravichandar},
      year={2026},
      eprint={2606.08828},
      archivePrefix={arXiv},
      primaryClass={cs.RO},
      url={https://arxiv.org/abs/2606.08828},
}

@misc{Dex-One2Many,
      title={{Dex-One2Many}: Learning Dexterous Manipulation from a Single Human Demonstration},
      author={Jusuk Lee and Sungha Kim and Yeonsoo Park and Jonguk Cheon and Yoonkyo Jung and Yongjun You and H. Jin Kim and Jia-Bin Huang and Furong Huang and Youngseok Jang and Seungjae Lee},
      year={2026},
      eprint={2610.12470},
      archivePrefix={arXiv},
      primaryClass={cs.RO},
      url={https://arxiv.org/abs/2610.12470},
}

@INPROCEEDINGS{HuDOR,
  author={Guzey, Irmak and Dai, Yinlong and Savva, Georgy and Bhirangi, Raunaq and Pinto, Lerrel},
  booktitle={2025 IEEE International Conference on Robotics and Automation (ICRA)},
  title={Bridging the Human to Robot Dexterity Gap Through Object-Oriented Rewards},
  year={2025},
  volume={},
  number={},
  pages={3344-3351},
  doi={10.1109/ICRA55743.2025.11128690}}

@INPROCEEDINGS{Vid2Robot,
    AUTHOR    = {Vidhi Jain AND Maria Attarian AND Nikhil J Joshi AND Ayzaan Wahid AND Danny Driess AND Quan Vuong AND Pannag R Sanketi AND Pierre Sermanet AND Stefan Welker AND Christine Chan AND Igor Gilitschenski AND Yonatan Bisk AND Debidatta Dwibedi},
    TITLE     = {{Vid2Robot: End-to-end Video-conditioned Policy Learning with Cross-Attention Transformers}},
    BOOKTITLE = {Proceedings of Robotics: Science and Systems},
    YEAR      = {2024},
    ADDRESS   = {Delft, Netherlands},
    MONTH     = {July},
    DOI       = {10.15607/RSS.2024.XX.052}
}

@INPROCEEDINGS{RHyME,
  author={Kedia, Kushal and Dan, Prithwish and Chao, Angela and Pace, Maximus A. and Choudhury, Sanjiban},
  booktitle={2025 IEEE International Conference on Robotics and Automation (ICRA)},
  title={One-Shot Imitation Under Mismatched Execution},
  year={2025},
  volume={},
  number={},
  pages={15649-15656},
  doi={10.1109/ICRA55743.2025.11128594}}

@misc{ViVLA,
      title={See Once, Then Act: Vision-Language-Action Model with Task Learning from One-Shot Video Demonstrations},
      author={Guangyan Chen and Meiling Wang and Qi Shao and Zichen Zhou and Weixin Mao and Te Cui and Minzhao Zhu and Yinan Deng and Luojie Yang and Zhanqi Zhang and Yi Yang and Hua Chen and Yufeng Yue},
      year={2025},
      eprint={2512.07582},
      archivePrefix={arXiv},
      primaryClass={cs.RO},
      url={https://arxiv.org/abs/2512.07582},
}

@article{Human2Robot, title={{Human2Robot}: Learning Robot Actions from Paired Human-Robot Videos}, volume={40}, url={https://ojs.aaai.org/index.php/AAAI/article/view/38086}, DOI={10.1609/aaai.v40i13.38086}, abstractNote={Distilling knowledge from human demonstrations is a promising way for robots to learn and act. Existing methods, which often rely on coarsely-aligned video pairs, are typically constrained to learning global or task-level features. As a result, they tend to neglect the fine-grained frame-level dynamics required for complex manipulation and generalization to novel tasks. We posit that this limitation stems from a vicious circle of inadequate datasets and the methods they inspire. To break this cycle, we propose a paradigm shift that treats fine-grained human-robot alignment as a conditional video generation problem. To this end, we first introduce H&amp;amp;R, a novel third-person dataset containing 2,600 episodes of precisely synchronized human and robot motions, collected using a VR teleoperation system. We then present Human2Robot, a framework designed to leverage this data. Human2Robot employs a Video Prediction Model to learn a rich and implicit representation of robot dynamics by generating robot videos from human input, which in turn guides a decoupled action decoder. Our real-world experiments demonstrate that this approach not only achieves high performance on seen tasks but also exhibits significant one-shot generalization to novel positions, objects, instances, and even new task categories.}, number={13}, journal={Proceedings of the AAAI Conference on Artificial Intelligence}, author={Xie, Sicheng and Cao, Haidong and Weng, Zejia and Xing, Zhen and Chen, Haoran and Shen, Shiwei and Leng, Jiaqi and Wu, Zuxuan and Jiang, Yu-Gang}, year={2026}, month={Mar.}, pages={11078–11086} }

@InProceedings{Gen2Act,
  title = 	 {{Gen2Act}: Human Video Generation in Novel Scenarios enables Generalizable Robot Manipulation},
  author =       {Bharadhwaj, Homanga and Dwibedi, Debidatta and Gupta, Abhinav and Tulsiani, Shubham and Doersch, Carl and Xiao, Ted and Shah, Dhruv and Xia, Fei and Sadigh, Dorsa and Kirmani, Sean},
  booktitle = 	 {Proceedings of The 9th Conference on Robot Learning},
  pages = 	 {3936--3951},
  year = 	 {2025},
  editor = 	 {Lim, Joseph and Song, Shuran and Park, Hae-Won},
  volume = 	 {305},
  series = 	 {Proceedings of Machine Learning Research},
  month = 	 {27--30 Sep},
  publisher =    {PMLR},
  url = 	 {https://proceedings.mlr.press/v305/bharadhwaj25a.html}
}

@INPROCEEDINGS{MimicDroid,
  author={Shah, Rutav and Liu, Shuijing and Wang, Qi and Jiang, Zhenyu and Kumar, Sateesh and Seo, Mingyo and Martín-Martín, Roberto and Zhu, Yuke},
  booktitle={2026 IEEE International Conference on Robotics and Automation (ICRA)},
  title={{MimicDroid}: In-Context Learning for Humanoid Robot Manipulation from Human Play Videos},
  year={2026},
  volume={},
  number={},
  pages={15916-15923},
  doi={10.1109/ICRA57385.2026.11696685}}

@INPROCEEDINGS{DemoDiffusion,
  author={Park, Sungjae and Bharadhwaj, Homanga and Tulsiani, Shubham},
  booktitle={2026 IEEE International Conference on Robotics and Automation (ICRA)},
  title={{DemoDiffusion}: One-Shot Human Imitation Using Pre-Trained Diffusion Policy},
  year={2026},
  volume={},
  number={},
  pages={16884-16891},
  doi={10.1109/ICRA57385.2026.11696851}}

@InProceedings{ToolFlowNet,
  title = 	 {{ToolFlowNet}: Robotic Manipulation with Tools via Predicting Tool Flow from Point Clouds},
  author =       {Seita, Daniel and Wang, Yufei and Shetty, Sarthak J and Li, Edward Yao and Erickson, Zackory and Held, David},
  booktitle = 	 {Proceedings of The 6th Conference on Robot Learning},
  pages = 	 {1038--1049},
  year = 	 {2022},
  editor = 	 {Liu, Karen and Kulic, Dana and Ichnowski, Jeff},
  volume = 	 {205},
  series = 	 {Proceedings of Machine Learning Research},
  month = 	 {14--18 Dec},
  publisher =    {PMLR},
  url = 	 {https://proceedings.mlr.press/v205/seita23a.html}
}

@InProceedings{PointWorld,
    author    = {Huang, Wenlong and Chao, Yu-Wei and Mousavian, Arsalan and Liu, Ming-Yu and Fox, Dieter and Mo, Kaichun and Fei-Fei, Li},
    title     = {{PointWorld}: Scaling {3D} World Models for In-The-Wild Robotic Manipulation},
    booktitle = {Proceedings of the IEEE/CVF Conference on Computer Vision and Pattern Recognition (CVPR)},
    month     = {June},
    year      = {2026},
    pages     = {20765-20779}
}

@InProceedings{DynPCAction,
  title = 	 {Generalist Robot Manipulation beyond Action Labeled Data},
  author =       {Spiridonov, Alexander and Zaech, Jan-Nico and Nikolov, Nikolay and Gool, Luc Van and Paudel, Danda Pani},
  booktitle = 	 {Proceedings of The 9th Conference on Robot Learning},
  pages = 	 {2643--2664},
  year = 	 {2025},
  editor = 	 {Lim, Joseph and Song, Shuran and Park, Hae-Won},
  volume = 	 {305},
  series = 	 {Proceedings of Machine Learning Research},
  month = 	 {27--30 Sep},
  publisher =    {PMLR},
  url = 	 {https://proceedings.mlr.press/v305/spiridonov25a.html}
}

@inproceedings{tapip3d,
 author = {Zhang, Bowei and Ke, Lei and Harley, Adam and Fragkiadaki, Katerina},
 booktitle = {Advances in Neural Information Processing Systems},
 doi = {10.52202/085713-4514},
 editor = {D. Belgrave and C. Zhang and H. Lin and R. Pascanu and P. Koniusz and M. Ghassemi and N. Chen},
 pages = {135284--135303},
 publisher = {Curran Associates, Inc.},
 title = {{TAPIP3D}: Tracking Any Point in Persistent {3D} Geometry},
 url = {https://proceedings.neurips.cc/paper_files/paper/2025/file/c4edc5113b4ffd4632718558fb66b9ef-Paper-Conference.pdf},
 volume = {38, Main Conference},
 year = {2025}
}

@inproceedings{sam3,
 author = {Carion, Nicolas and Gustafson, Laura and Hu, Yuan-Ting and Debnath, Shoubhik and Hu, Ronghang and Suris Coll-Vinent, Didac and Ryali, Chaitanya and Alwala, Kalyan Vasudev and Khedr, Haitham and Huang, Andrew and Lei, Jie and Ma, Tengyu and Guo, Baishan and Kalla, Arpit and Marks, Markus and Greer, Joseph and Wang, Meng and Sun, Peize and R\"{a}dle, Roman and Afouras, Triantafyllos and Mavroudi, Effrosyni and Xu, Katherine and Wu, Tsung-Han and Zhou, Yu and Momeni, Liliane and HAZRA, RISHI and Ding, Shuangrui and Vaze, Sagar and Porcher, Francois and Li, Feng and Li, Siyuan and Kamath, Aishwarya and Cheng, Ho Kei and Dollar, Piotr and Ravi, Nikhila and Saenko, Kate and Zhang, Pengchuan and Feichtenhofer, Christoph},
 booktitle = {International Conference on Learning Representations},
 editor = {C. Vondrick and B. Hariharan and C. Raffel and L. Pinto and D. Yang and A. Faust},
 pages = {138846--138923},
 title = {{SAM 3}: Segment Anything with Concepts},
 url = {https://proceedings.iclr.cc/paper_files/paper/2026/file/e0982cbc81401df3430ee1ff780dc7a2-Paper-Conference.pdf},
 volume = {2026},
 year = {2026}
}

@InProceedings{PTv3,
    author    = {Wu, Xiaoyang and Jiang, Li and Wang, Peng-Shuai and Liu, Zhijian and Liu, Xihui and Qiao, Yu and Ouyang, Wanli and He, Tong and Zhao, Hengshuang},
    title     = {Point Transformer {V3}: Simpler Faster Stronger},
    booktitle = {Proceedings of the IEEE/CVF Conference on Computer Vision and Pattern Recognition (CVPR)},
    month     = {June},
    year      = {2024},
    pages     = {4840-4851}
}

@InProceedings{FoundationStereo,
    author    = {Wen, Bowen and Trepte, Matthew and Aribido, Joseph and Kautz, Jan and Gallo, Orazio and Birchfield, Stan},
    title     = {{FoundationStereo}: Zero-Shot Stereo Matching},
    booktitle = {Proceedings of the IEEE/CVF Conference on Computer Vision and Pattern Recognition (CVPR)},
    month     = {June},
    year      = {2025},
    pages     = {5249-5260}
}

@InProceedings{PhysTwin,
    author    = {Jiang, Hanxiao and Hsu, Hao-Yu and Zhang, Kaifeng and Yu, Hsin-Ni and Wang, Shenlong and Li, Yunzhu},
    title     = {{PhysTwin}: Physics-Informed Reconstruction and Simulation of Deformable Objects from Videos},
    booktitle = {Proceedings of the IEEE/CVF International Conference on Computer Vision (ICCV)},
    month     = {October},
    year      = {2025},
    pages     = {7219-7230}
}

@InProceedings{9Dpose,
author = {Zhou, Yi and Barnes, Connelly and Lu, Jingwan and Yang, Jimei and Li, Hao},
title = {On the Continuity of Rotation Representations in Neural Networks},
booktitle = {Proceedings of the IEEE/CVF Conference on Computer Vision and Pattern Recognition (CVPR)},
month = {June},
year = {2019}
}

@INPROCEEDINGS{graspgen,
  author={Murali, Adithyavairavan and Sundaralingam, Balakumar and Chao, Yu-Wei and Yuan, Wentao and Yamada, Jun and Carlson, Mark and Ramos, Fabio and Birchfield, Stan and Fox, Dieter and Eppner, Clemens},
  booktitle={2026 IEEE International Conference on Robotics and Automation (ICRA)},
  title={{GraspGen}: A Diffusion-based Framework for {6-DOF} Grasping with On-Generator Training},
  year={2026},
  volume={},
  number={},
  pages={16704-16711},
  doi={10.1109/ICRA57385.2026.11696426}}

@misc{HOST,
  title={Robots Acquire Manipulation Skills in Seconds from a Single Human Video},
  author={Guangyan Chen and Meiling Wang and Te Cui and Zichen Zhou and Qi Shao and Shalfun Li and Hang Su and Roy Gan and Hao Wang and Mengyin Fu and Yi Yang and Yufeng Yue},
  year={2026},
  eprint={2607.20033},
  archivePrefix={arXiv},
  primaryClass={cs.RO},
  url={https://arxiv.org/abs/2607.20033},
}
}

\clearpage
\maketitlesupplementary

\appendix

\section{Flow Transfer Details}
\label{sec: supp flow transfer}

\paragraph{VLM prompting for object correspondence.}
We provide Claude Opus 5.5 with five images and a text prompt, and it answers in a fixed JSON schema with the integer fields \texttt{live\_object} and \texttt{live\_target} and a free-text field \texttt{notes}. The images are (1) the demonstration's first frame with the manipulated object outlined and labeled M, the target outlined and labeled T where there is one, and 15 of the object tracks drawn and colored from blue (start) to red (end); (2) the demonstration's last frame; (3) zoomed crops of M and T; (4) the new scene with the candidate detections outlined and numbered; (5) zoomed crops of the candidates with the same numbers. The candidates are the new scene's SAM~3 ``object'' detections whose center lies within 50\,cm of the center of the demonstrated object or target, a heuristic we chose for our experiments. The prompt is
\begin{quote}\small
Image 1: the first frame of a human demonstration. The manipulated object is outlined in orange and labeled M; the colored lines are its tracked motion (blue = start, red = end).\,\textlangle\textit{target line}\textrangle{}
Image 2: the last frame of the demonstration.
Image 3: zoomed crops of \textlangle\textit{M and T}\textrangle{} from image 1.
Image 4: the robot's scene, seen by the same camera. The numbered green outlines are the objects detected around the work area; image 5 shows zoomed crops of them with the same numbers.
The robot has to do the same task in its scene: \textlangle\textit{goal text}\textrangle{} Which candidate should be manipulated like M?\,\textlangle\textit{target question}\textrangle{} Only objects on the robot's work table (the large table where the demonstration happened) are part of the task, not objects on side tables, shelves or in the background. The objects in the robot's scene may differ from the demonstrated ones in kind, color, size, position, orientation and height.\,\textlangle\textit{target hint}\textrangle{} When identical objects fit a role equally well, prefer the assignment whose spatial arrangement best matches the demo. Answer -1 for a role only if no candidate could play it.
\end{quote}
Following the goal reference identified as in Sec.~\ref{sec: Flow Transfer from Human demo}, We set \textlangle\textit{goal text}\textrangle{} as ``move an object relative to a target, as M is moved relative to T.'' when the goal reference is a target object, ``move an object to a place in the scene, as M is moved.'' when the reference is a location in the scene, and ``change an object itself, as M is changed (parts of it move relative to the rest).'' when the object is its own reference. When the demo has a target, \textlangle\textit{target line}\textrangle{} is set to ``The object it is moved relative to (the target) is outlined in blue and labeled T.'', \textlangle\textit{target question}\textrangle{} is ``Which candidate plays the role of T?'', and \textlangle\textit{target hint}\textrangle{} is ``The target may also be a different kind of object, as long as it can receive the manipulated object in the same way (another container, a surface to put it on, another object to stack it on, ...); pick the most suitable one.''. Without a target, \textlangle\textit{target question}\textrangle{} becomes ``(There is no target: answer -1 for live\_target.)'', and \textlangle\textit{target line}\textrangle{} and \textlangle\textit{target hint}\textrangle{} are omitted.

\emph{Fallback.} An answer that names no object, or an out-of-range index, is replaced by the geometric choice. The distance between a new detection $a$ and a demonstrated one $b$ is
\begin{equation*}
d(a, b) = \frac{\|\bar{\mathbf{x}}_a - \bar{\mathbf{x}}_b\|}{10\,\mathrm{cm}} + \tfrac{1}{2}\Big|\log \frac{\ell_a}{\ell_b}\Big| + \tfrac{1}{2}\Big|\log \frac{z_a}{z_b}\Big|,
\end{equation*}
where $\bar{\mathbf{x}}$ is the median of the detection's points, $\ell$ the square root of its footprint-rectangle area and $z$ the height of the object. For both the object and the target, the detection with the smallest $d$ to its demonstrated counterpart is chosen. A target is inadmissible if it is the object itself or a detection the object already stands on. If the chosen target is inadmissible, we instead take the object-target pair with the smallest sum of the two distances among the admissible pairs. If the VLM's object is valid but its target is missing or inadmissible, the object is kept and paired with its best geometric target. If no admissible target exists at all, the demonstration target is dropped and the goal reference is identified again without it.

\begin{figure}[t]
    \centering
    \includegraphics[width=\columnwidth]{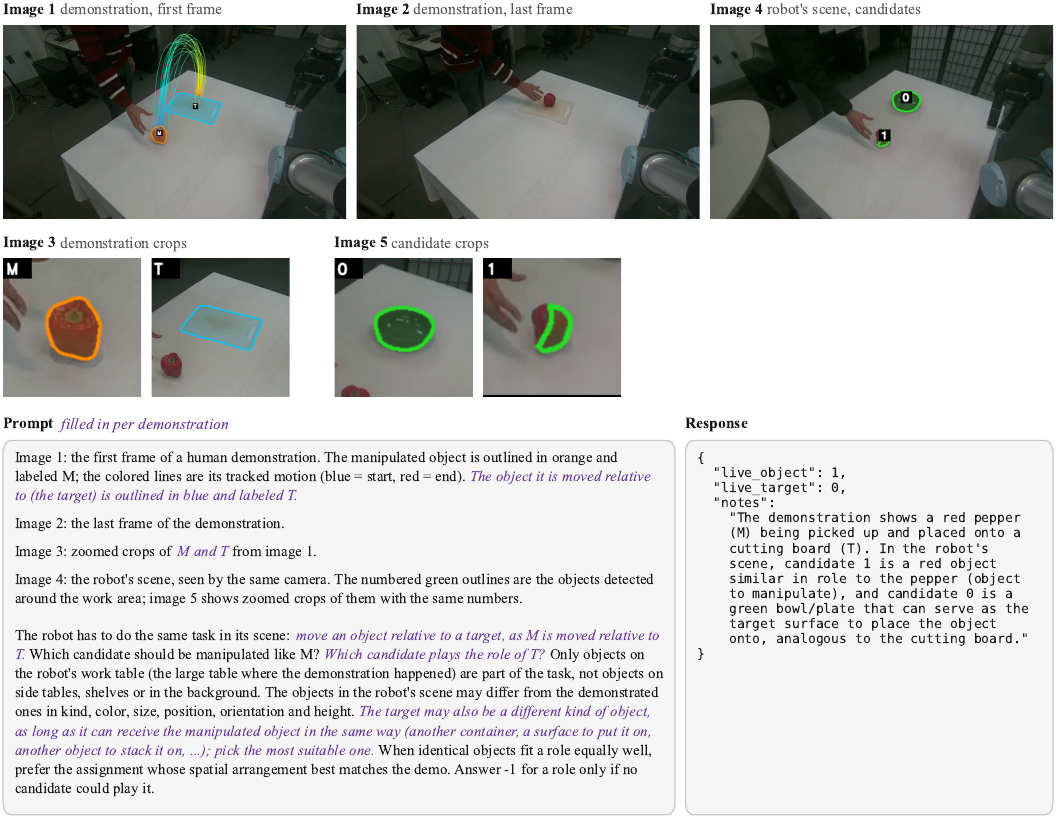}
    \includegraphics[width=\columnwidth]{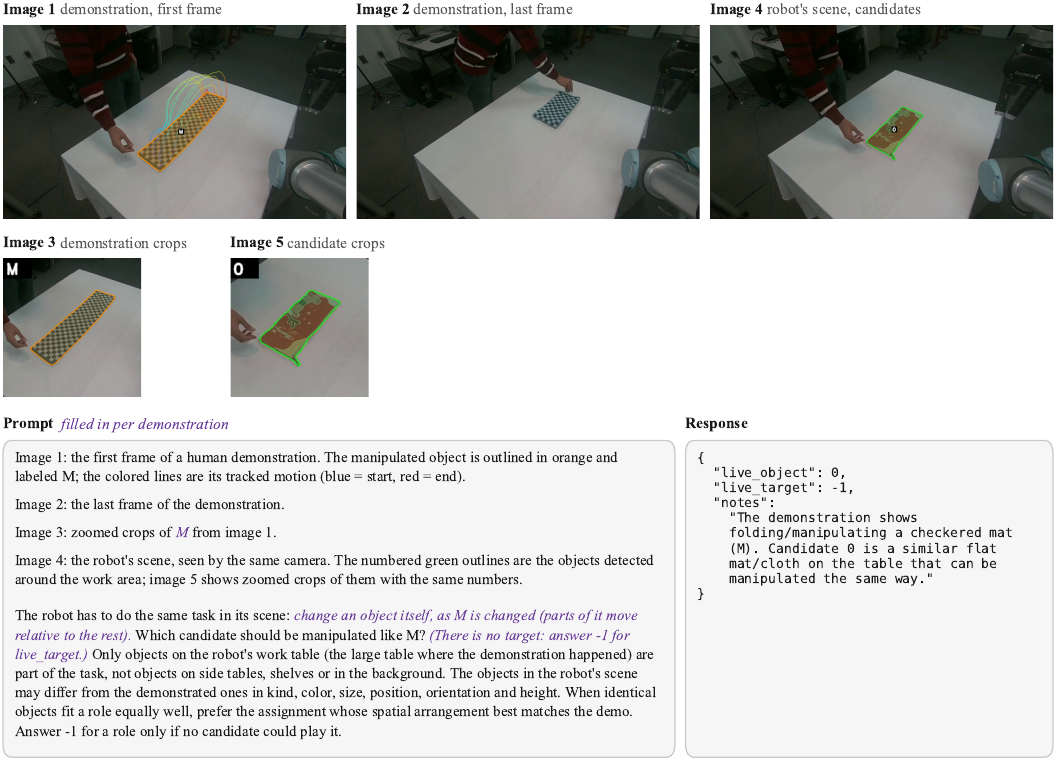}
    \caption{\textbf{VLM object correspondence.} The five input images and the returned selection for a Place and a Fold demonstration.}
    \label{fig: supp vlm examples}
\end{figure}

\paragraph{Canonical frame and axis assignment.}
The table plane is fitted with RANSAC to the scene points within 45\,cm of the object, excluding the object, target and human masks. The footprint of an object is its 3D mask projected onto this plane, and the minimum-area rectangle of it gives the canonical frame. We use $\theta_{\max} = 60^\circ$ in Eq.~\ref{eq:axes}, and for a near-square footprint, $r_d \approx r_k$ for all $k$ and the aspect term no longer discriminates, the reorientation term then selects the smallest rotation, so the correspondence follows the object's orientation in the image and absorbs at most $45^\circ$. In Eq.~\ref{eq:field}, we use $|\mathcal{N}_j| = 8$ demonstration tracks nearest to $\mathbf{u}_j$, with weights $w_{ij} \propto (\|\mathbf{u}_j - \mathbf{u}_i\| + \epsilon)^{-2}$, $\epsilon = 0.02$, normalised to sum to one.

\paragraph{Rigid-motion transfer.}
The object mask can include a part that does not move, such as the cabinet face around a drawer. A single rigid motion fitted to all tracks would then average the moving and the static part. When at least 30\% of the object tracks have a largest displacement below half the 90th percentile of the largest displacements over all object tracks, the object therefore has a static part; $\mathbf{g}(t)$ and $\mathbf{R}(t)$ are fitted to the remaining tracks only, and each new point takes the moving or static label held by the majority of its 8 nearest demonstration tracks in canonical coordinates, so that isolated mislabeled tracks do not decide a point's label. Static points keep their position. Tracks that drift or are occluded by the hand would bias the per-frame Kabsch fit, so it is made robust by three reweighting rounds that keep the tracks with residual below $\max(3\,\mathrm{cm},\, 2.5 \times \text{median residual})$; the 3\,cm floor keeps ordinary tracking noise from being rejected.

\emph{Heading and target scale.} For a target-relative task, what is preserved is how the object moves with respect to the target, not its absolute direction in the scene. $\mathbf{R}_f$ is therefore the rotation about the table normal between the horizontal directions from the object start to the target centroid in the demonstration and in the new scene, so that the object approaches the new target from the same relative side. It is the identity when the goal is fixed in the scene, since there the demonstrated direction itself is the goal. The horizontal scale of $T_\tau$ is $s_\tau = \mathrm{clip}\big(\ell_\tau / \ell_{\tau_d},\, 0.5,\, 2\big)$, with $\ell$ the footprint size defined above, so that an object placed off-center on a large target lands at the same relative position on a smaller one instead of beside it. The clip bounds the effect of a wrong footprint from a partial or overgrown mask.

\emph{Blending weights.} With $u(t) \in [0, 1]$ the arc length of $\mathbf{g}$ up to frame $t$ divided by its total length, $\alpha(t) = 3u^2 - 2u^3$. Using arc length rather than time makes the blend independent of the demonstrator's speed and pauses, and the zero slope of $\alpha$ at both ends makes the path leave exactly as under $T_o$ and arrive exactly as under $T_\tau$, without a kink. Let $\eta(t)$ be the height of $\mathbf{g}(t)$ above the table, $t_p = \arg\max_t \eta(t)$, and $\Delta z$ how much higher the new object starts relative to the new target than the demonstrated object did relative to the demonstrated target. Then
\begin{equation*}
\sigma(t) =
\begin{cases}
\mathbf{1}[t \ge t_p]\; \dfrac{\eta(t_p) - \eta(t)}{\eta(t_p) - \eta(T)} & \Delta z > 0, \\[8pt]
\min\!\Big(1, \dfrac{\eta(t) - \eta(0)}{\eta(t_p) - \eta(0)}\Big) & \Delta z < 0, \\[6pt]
\alpha(t) & \text{otherwise},
\end{cases}
\end{equation*}
clipped to $[0, 1]$ and made non-decreasing, so the level difference is taken up during the demonstrated descent when the new object starts higher, and during the demonstrated ascent when it starts lower. Spreading it along the whole path instead would make an object that starts on a box head downwards while still above the box, or one moving onto a higher target approach it too low. The arc-length weight is used instead when the corresponding vertical motion is shorter than 2\,cm, as there is then no demonstrated vertical move to absorb the difference.

\emph{Clearance.} Keeping the demonstrated lift height would fail to clear a taller target (a cup stacked on a cup) and lift needlessly high over a flat one. We instead keep the demonstrated clearance over whichever is higher, the target or the surface the object starts on. The demonstrated margin is $m = \max_t \eta(t) - \max(z_{\tau_d}, b_d)$, where $z_{\tau_d}$ is the 95th height percentile of the demonstrated target and $b_d$ the 5th height percentile of the demonstrated object at the start, i.e.\ the surface it stands on; percentiles rather than extremes make both robust to depth noise. The height of the new path is $h = \max(z_\tau, b) + m$ with the corresponding quantities of the new scene. Let $\hat\eta(t)$ be the height of the blended path $\hat{\mathbf{g}}(t)$ and $\bar\eta(t) = \hat\eta(0) + \sigma(t)\big(\hat\eta(T) - \hat\eta(0)\big)$ the baseline from its start height to its end height. The part above the baseline, $\hat\eta(t) - \bar\eta(t)$, is rescaled by a factor $k$ so that the highest point reaches $h$. Since $\sigma(0) = 0$ and $\sigma(T) = 1$, this equals rescaling the heights of $T_o$ about the start and those of $T_\tau$ about the end by $k$ and blending them with $\sigma$, which is the height adjustment of Sec.~\ref{sec: Flow Transfer from Human demo}. The reduction is limited to $k \ge 0.2$, so a lower target never removes the lift and drags the object across the table. The adjustment is skipped when this part rises less than 1\,cm, since a motion without a demonstrated lift (sliding, pushing) should not gain one, and it applies only to target goals, since a goal fixed in the scene has no target to clear.

\begin{figure}[t]
    \centering
    \includegraphics[width=\columnwidth]{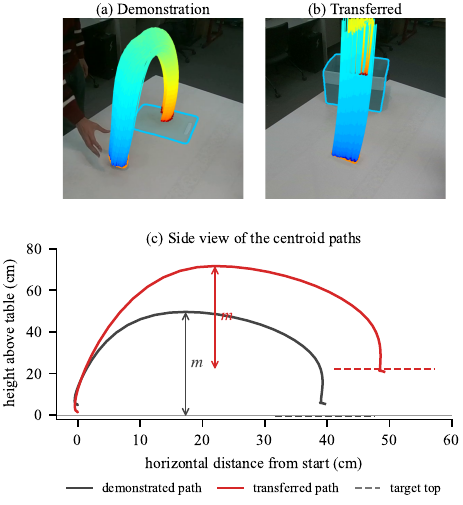}
    \caption{\textbf{Rigid-motion transfer to a target of different size.} (a) A pepper (orange) is placed on a flat cutting board (cyan). (b) The flow transferred to a robot trial whose target is a tall box. Tracks are colored by time, from blue to red. (c) Height of the centroid path above the table against the horizontal distance from its start. The transferred path keeps the demonstrated margin $m$ over the higher target, so it lifts higher, and it reaches the new target's centroid. }
    \label{fig: supp rigid target size}
\end{figure}

\paragraph{Closed-loop tracking and guidance.}
The camera streams RGB-D at 30\,fps, of which every third frame is used (10\,fps). TAPIP3D runs at $384 \times 512$ with 6 refinement iterations and a $16 \times 16$ support grid on windows of 16 frames, advanced by 8 new frames, so tracks are updated every 0.8\,s. A point is visible when TAPIP3D's visibility probability exceeds 0.9, it projects inside the image, and its depth lies in $[0.1, 2]$\,m. At most 400 transferred points are tracked, drawn uniformly from the object's pixel grid. Each point has 8 neighbors fixed on the transferred start shape. A visible point is rejected as an outlier when its displacement in a frame differs by more than 3\,cm from the median displacement of its visible neighbors, and rejected or invisible points move with that median (the global median when no neighbor is visible). The progress $t^\ast$ is searched within 30 frames of its previous value, frames within 1\,cm of the minimum mean distance tie, and the latest of them at or after the previous $t^\ast$ is taken. The horizon is $H = 40$ frames of the transferred flow (1.33\,s at 30\,fps), and the guidance of Eq.~\ref{eq:guidance} is sampled every 4 frames, which gives the 11 time steps of the model ($0.133$\,s apart). After each prediction, the gripper motion up to step 5 of 10 (20 frames, 0.67\,s) is executed, and the model is queried again on frames captured after the motion. Execution ends when at least 60\% of the tracked points lie within 3\,cm/6\,cm of their final transferred position for rigid/deformable objects.

\paragraph{Hyperparameter summary.}
Tab.~\ref{tab: supp hyperparameters} lists the constants of Sec.~\ref{sec: Flow Transfer from Human demo} and this section.

\begin{table}[t]
    \centering
    \small
    \caption{\textbf{Flow transfer and closed-loop constants.}}
    \label{tab: supp hyperparameters}
    \resizebox{\columnwidth}{!}{%
    \begin{tabular}{@{}lr@{}}
        \toprule
        Constant & Value \\
        \midrule
        \multicolumn{2}{@{}l}{\emph{Object correspondence}} \\
        Candidate radius around demonstrated objects & 50\,cm \\
        \midrule
        \multicolumn{2}{@{}l}{\emph{Point correspondence and transfer}} \\
        Table-plane fit radius & 45\,cm \\
        $\theta_{\max}$ & $60^\circ$ \\
        $|\mathcal{N}_j|$, IDW exponent, $\epsilon$ & 8, 2, 0.02 \\
        Static part (fraction of slow tracks) / label neighbors & $\ge$ 30\% / 8 \\
        Kabsch inlier residual & $\max(3\,\text{cm}, 2.5\,\text{median})$ \\
        Target scale clip & $[0.5, 2]$ \\
        Min.\ vertical motion for $\sigma$ & 2\,cm \\
        Clearance: min.\ lift / min.\ $k$ & 1\,cm / 0.2 \\
        \midrule
        \multicolumn{2}{@{}l}{\emph{Closed loop}} \\
        Camera rate / frames used & 30\,fps / every 3rd \\
        TAPIP3D window / step & 16 / 8 frames \\
        Visibility threshold / valid depth & 0.9 / $[0.1, 2]$\,m \\
        Tracked points & 400 \\
        Neighbors / outlier threshold & 8 / 3\,cm \\
        Progress search window / tie tolerance & 30 frames / 1\,cm \\
        Horizon $H$ & 40 frames (1.33\,s) \\
        Model steps / frames per step & 11 / 4 \\
        Executed steps per query & 5 of 10 \\
        Success distance (rigid / deformable) / fraction & 3 / 6\,cm / 60\% \\
        \bottomrule
    \end{tabular}}
\end{table}

\begin{figure*}[t]
    \centering
    \includegraphics[width=\textwidth]{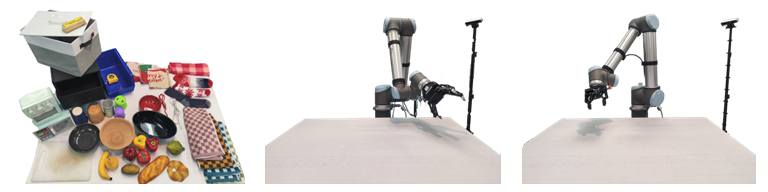}
    \caption{\textbf{Experimental setup.} Left: the objects used across the five tasks. Middle: the UR10 with the Robotiq 3F gripper used in the main experiments. Right: the same arm with the Robotiq 2F-85 gripper used in the embodiment ablation. A single RealSense D455 RGB-D camera on the tripod observes the workspace from the same viewpoint used for the human demonstrations.}
    \label{fig: supp setup}
\end{figure*}

\section{O2RFlow Implementation Details}
\label{sec: supp model}

\paragraph{Architecture.}
The backbone is a Point Transformer V3 with five encoder stages of depths $(2, 2, 2, 6, 2)$, channels $(64, 64, 128, 256, 512)$ and $(2, 4, 8, 16, 32)$ attention heads, and four decoder stages of depths $(2, 2, 2, 2)$, channels $(64, 64, 128, 256)$ and $(4, 4, 8, 16)$ heads. Attention is computed within serialized patches of 64 points, on a 1.5\,cm grid, with MLP ratio 4 and stochastic depth 0.3. The input cloud consists of the $N = 64$ gripper points at the current time and the 512 scene points at each of the 11 time steps. Scene features consist position, color, normal and gripper features additionally have gripper-open flag and the distance to the nearest scene point at each of the 11 steps. These are each projected to 64 dimensions by a two-layer MLP. A learnable temporal embedding of the time step (a two-layer MLP) is added to every point, and a learnable robot embedding to the gripper points to distinguish robot points from scene points. The output feature of each gripper point is decoded directly by the dynamics head, an MLP $64 \to 128 \to 128$ followed by a linear layer to the $3 \times 10$ displacements of the 10 future steps. The model has 46.4\,M parameters.

\paragraph{Input preprocessing.}
Inputs are expressed in the robot base frame and centered on the mean of the first-frame scene and gripper points; features are normalized with per-dimension statistics computed on the training set. The horizon is 11 steps of $0.133$\,s. At inference, object normals are estimated from the live depth and rotated along each guidance path by local Kabsch fits of the 8 nearest points, and object colors are taken from the live image. Gripper points are sampled once on the visual meshes of the gripper links of the URDF, allocated to each mesh in proportion to its area, and posed by forward kinematics with the current finger positions.

\paragraph{Training.}
We use AdamW ($\beta = (0.9, 0.999)$, weight decay 0.01) with a learning rate of $3 \times 10^{-4}$, held for 3000 steps and then decayed by a cosine schedule over 1000 steps to $5 \times 10^{-5}$, gradient clipping at norm 5 and mixed precision. The global batch size is 640, trained on 8 NVIDIA A4000 GPUs for 70k steps. For data augmentation, we randomly rotate each training sample about the vertical axis, scale it by a factor in $[0.9, 1.1]$ and mirror it.

\section{Runtime and Hardware}
\label{sec: supp runtime}

\paragraph{Experimental setup.}
Fig.~\ref{fig: supp setup} shows the setup: a UR10 arm with a Robotiq 2F or 3F gripper, a static Intel RealSense D455 observing the work table, and the test objects. The demonstrations are recorded with the same camera at the same pose, which also observes the robot at execution.

Deployment runs on a single workstation with an NVIDIA GeForce RTX 4090 (24\,GB) and an Intel Core i9-13900K, connected to a UR10 arm, a Robotiq 3F gripper and a static Intel RealSense D455. The perception pipeline uses $640 \times 360$ RGB-D at 30\,fps, aligned to the colour camera; images for the figures are recorded at $1280 \times 720$ from the same stream. Tracking and querying run in separate threads: TAPIP3D updates the point positions every 8 used frames (0.8\,s), while each model query uses the latest state, so the loop advances by one executed motion per query rather than at a fixed rate.

\begin{table}[t]
    \centering
    \small
    \caption{\textbf{Per-stage latency} on the deployment hardware, excluding model loading. One-time stages are means over three demonstration--scene pairs, per-step stages are average over 11 steps. Demonstration tracking depends on the number of object points and frames (663 points over 69 frames for Place, 8793 over 224 for Fold). Flow transfer includes SAM~3 object detection (5.2\,s).}
    \label{tab: supp runtime}
    \resizebox{\columnwidth}{!}{%
    \begin{tabular}{@{}llr@{}}
        \toprule
        & Stage & Time (s) \\
        \midrule
        \multirow{4}{*}{One-time} & Demonstration tracking (TAPIP3D) & 6--185 \\
        & VLM query & 12.8 \\
        & Flow transfer & 6.3 \\
        & GraspGen & 0.37 \\
        \midrule
        \multirow{4}{*}{Per step} & TAPIP3D window update & 0.61 \\
        & O2RFlow inference & 0.037 \\
        & Kabsch pose recovery & 0.046 \\
        \bottomrule
    \end{tabular}}
\end{table}

\section{Failure Analysis}
\label{sec: supp failures}

Tab.~\ref{tab: supp failures} breaks down the failed trials of each method by cause. \emph{Grasp} counts trials where the object slipped or was dropped during grasping, \emph{Tracking} those where object points were lost during closed-loop execution, \emph{Execution} those where the gripper moved but did not complete the task, \emph{Collision} those where the gripper motion was obstructed by contact with the table or another object, and \emph{Transfer} those where the mechanism that carries the demonstration into the current scene produced a wrong trajectory, which is BundleSDF pose estimation and relative grasp-motion transfer for HRT1, the VLM-generated plan for SeeDo, and our flow transfer pipeline for all flow-based methods.

Failures of the one-shot baselines split almost evenly between transfer (33 for HRT1, 39 for SeeDo) and execution (34 and 40). The transfer failures reflect pose drift under object identity changes and name-based object lookup, respectively. No flow-based method fails in transfer, so they differ only in how the flow is executed. The rigid executor accumulates 22 collisions, due to the over-rotated gripper poses produced by a rigid fit on deformable flow. Im2Flow2Act fails mostly in execution, as its directly predicted actions do not transfer to the unseen gripper. O2RFlow has the fewest failures overall and the fewest execution failures compared to the rigid executor and Im2Flow2Act. Grasp failures are comparable across the flow-based methods since all share GraspGen.

\begin{table}[t]
    \centering
    \small
    \caption{\textbf{Failure breakdown} (counts over 100 trials).}
    \label{tab: supp failures}
    \resizebox{\columnwidth}{!}{%
    \begin{tabular}{@{}lccccc@{}}
        \toprule
        Method & Grasp & Tracking & Execution & Collision & Transfer \\
        \midrule
        HRT1 & 12 & -- & 34 & 5 & 33 \\
        SeeDo & 8 & -- & 40 & 0 & 39 \\
        Rigid executor & 7 & 3 & 28 & 22 & 0 \\
        Im2Flow2Act & 5 & 1 & 60 & 3 & 0 \\
        O2RFlow & 6 & 0 & 21 & 4 & 0 \\
        \bottomrule
    \end{tabular}}
\end{table}

\end{document}